\documentclass[10pt,twocolumn,letterpaper]{article}
\usepackage[T1]{fontenc}
\usepackage[utf8]{inputenc}
\usepackage{lmodern}
\usepackage[english]{babel}
\usepackage[letterpaper,margin=0.8in,columnsep=0.25in]{geometry}
\usepackage{microtype}
\usepackage{graphicx}
\usepackage{amsmath,amssymb,booktabs}
\usepackage[numbers,sort&compress]{natbib}
\usepackage[dvipsnames]{xcolor}
\usepackage[font=small,labelfont=bf]{caption}
\usepackage{subcaption}
\usepackage{placeins,float}
\usepackage{enumitem}
\usepackage{algorithm}
\usepackage{algpseudocode}
\usepackage{fvextra}
\ifcsname lx@add@creator\endcsname
  \makeatletter
  \newcommand{\promptline}[1]{%
    \if\relax\detokenize{#1}\relax
      \par
    \else
      \ifhmode\newline\fi#1%
    \fi}
  \newenvironment{promptbox}{%
    \let\FV@ListProcessLine@i\promptline
    \let\FV@ListProcessLastLine\@empty
  }{}
  \makeatother
  \newenvironment{skillbox}{}{}
  \newcommand{\allowboxbreak}{}
\else
\usepackage[most]{tcolorbox}
\newtcolorbox{promptbox}{breakable,colback=gray!4,colframe=gray!50,boxrule=0.4pt,arc=1pt,left=6pt,right=6pt,top=4pt,bottom=4pt,fontupper=\small}
\makeatletter
\newcommand{\skillparagraph}{\@startsection{paragraph}{4}{\z@}%
  {0.8ex plus 0.2ex minus 0.1ex}{-0.7em}{\normalfont\small\bfseries}}
\newcommand{\allowboxbreak}{\@nobreakfalse}
\makeatother
\newtcolorbox{skillbox}{breakable,colback=orange!3,colframe=orange!45!black,boxrule=0.4pt,arc=1pt,left=6pt,right=6pt,top=4pt,bottom=4pt,fontupper=\small,before upper={\let\paragraph\skillparagraph}}
\fi
\definecolor{linkblue}{rgb}{0.12,0.30,0.52}
\usepackage[breaklinks,colorlinks,allcolors=linkblue,bookmarksnumbered]{hyperref}
\newcommand{\name}{SkillGEM}
\newcommand{\gemExpansion}{\textbf{G}eneralizable Skill Discovery through Action--\textbf{E}ffect \textbf{M}ining}
\title{SkillGEM: Agentic Skill Discovery through Action--Effect Mining\\-- A Case Study on Real-World Robot Garment Manipulation}
\newcommand{\skillgemByline}[3]{%
  #1Jieao\nobreakspace{}Shi\textsuperscript{1,3,*}#3%
  Yudi\nobreakspace{}Lin\textsuperscript{2,*}#3%
  Chongkai\nobreakspace{}Gao\textsuperscript{1,*}#3%
  Yoonchang\nobreakspace{}Sung\textsuperscript{2,\dag}#3%
  Lin\nobreakspace{}Shao\textsuperscript{1,3,\dag}\\[0.5em]
  {#2\textsuperscript{1}National\nobreakspace{}University\nobreakspace{}of\nobreakspace{}Singapore#3%
   \textsuperscript{2}Nanyang\nobreakspace{}Technological\nobreakspace{}University#3%
   \textsuperscript{3}RoboScience}\\[0.3em]
  {\small\textsuperscript{*}Equal\nobreakspace{}contribution\quad
   \textsuperscript{\dag}Corresponding\nobreakspace{}authors}%
}
\ifcsname lx@add@creator\endcsname
  \author{\skillgemByline{\small}{\footnotesize}{\enspace}}
\else
  \author{\skillgemByline{}{\normalsize}{\quad}}
\fi

\date{}
\hypersetup{
  pdftitle={SkillGEM: Agentic Skill Discovery through Action--Effect Mining -- A Case Study on Real-World Robot Garment Manipulation},
  pdfauthor={Jieao Shi, Yudi Lin, Chongkai Gao, Yoonchang Sung, Lin Shao},
  pdfsubject={Robotic garment manipulation and skill discovery},
  pdfkeywords={robotics, garment manipulation, skill discovery, vision-language agents}
}
\begin{document}
\maketitle
\begin{abstract}

Recent advances in vision-language agents have enabled strong zero-shot performance on semantically grounded robot manipulation tasks, such as long-horizon pick-and-place tasks. However, their effectiveness remains limited in more complex tasks like real-world garment unfolding, where severe self-occlusion and complex deformable dynamics lead to inefficient exploration and low success rates. To address these challenges, we present \name, a framework for \gemExpansion\ (GEM). It discovers and consolidates reusable manipulation skills from an agent's own zero-shot garment unfolding experience. Our key insight is to identify transitions with discrepancies between the agent's stated intentions and observed outcomes, then consolidate them into reusable observation-conditioned manipulation skills after assessing their capability to solve previously encountered challenging observations.  Real-world garment unfolding experiments demonstrate that \name\ largely improves task success rates and expands the range of challenging configurations the agent can resolve. With the skill library frozen after acquisition on a single source T-shirt, \name\ achieves a 93.3\% unfolding
  success rate on seven unseen T-shirts, compared with 52.4\% for the zero-shot base agent. Project page: \href{https://whiteeurya.github.io/SkillGEM/}{whiteeurya.github.io/SkillGEM}.

\end{abstract}

\begin{figure}[ht]
    \centering
    \includegraphics[width=\linewidth]{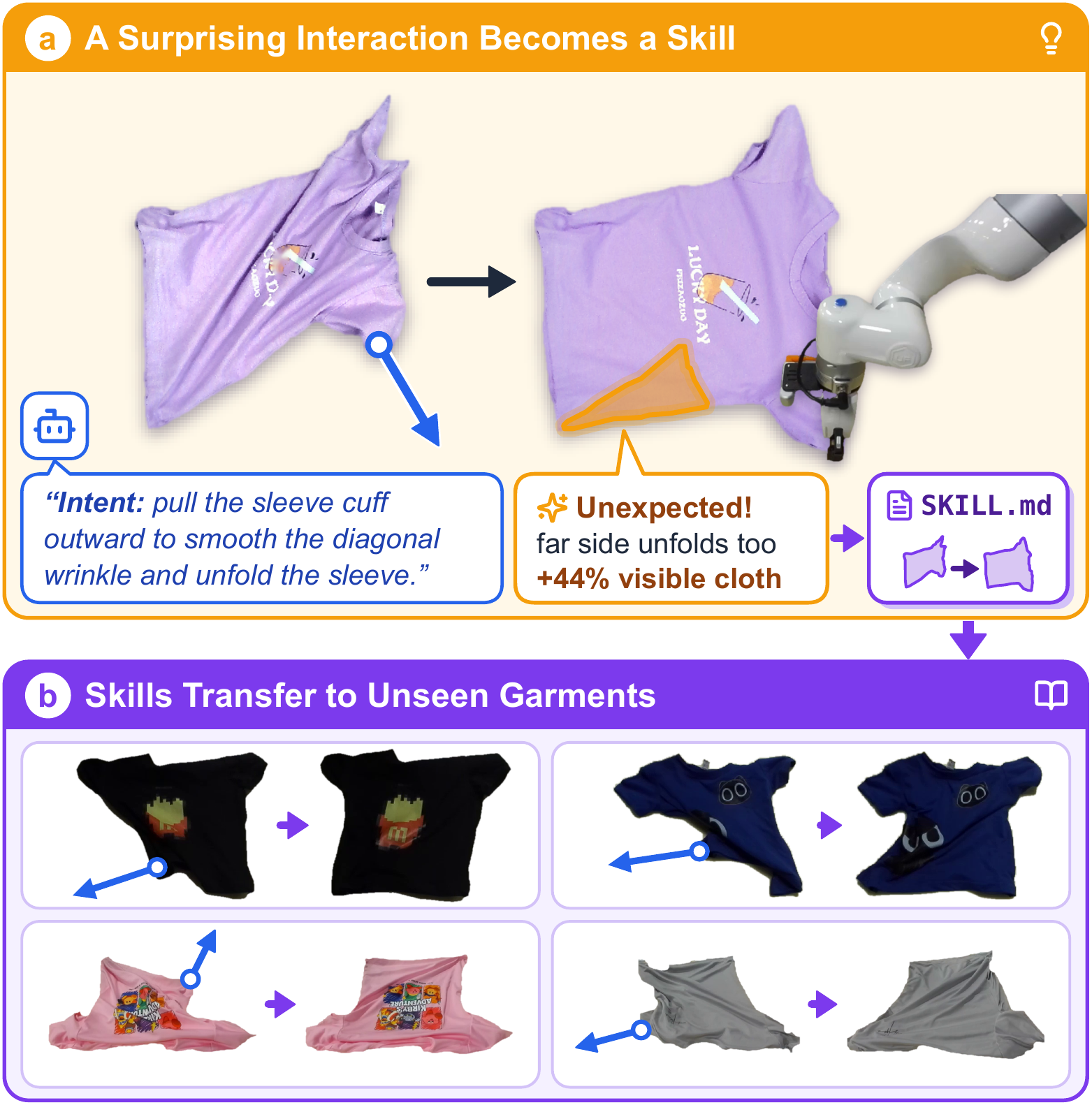}
    \caption{\textbf{\name\ turns surprising interactions into reusable skills.}
  \textbf{(a)} The agent intends a local fix (blue), pulling a sleeve cuff
  outward, but the far side of the garment unfolds too (orange, $+44\%$
  visible area). \name\ consolidates this unexpected effect into a skill.
  \textbf{(b)} The discovered skills transfer to unseen garments: a single
  pull squares up a skewed body.}
    \label{fig:teaser}
\end{figure}

\section{Introduction}

\begin{figure*}[t]
    \centering
    \includegraphics[width=\textwidth]{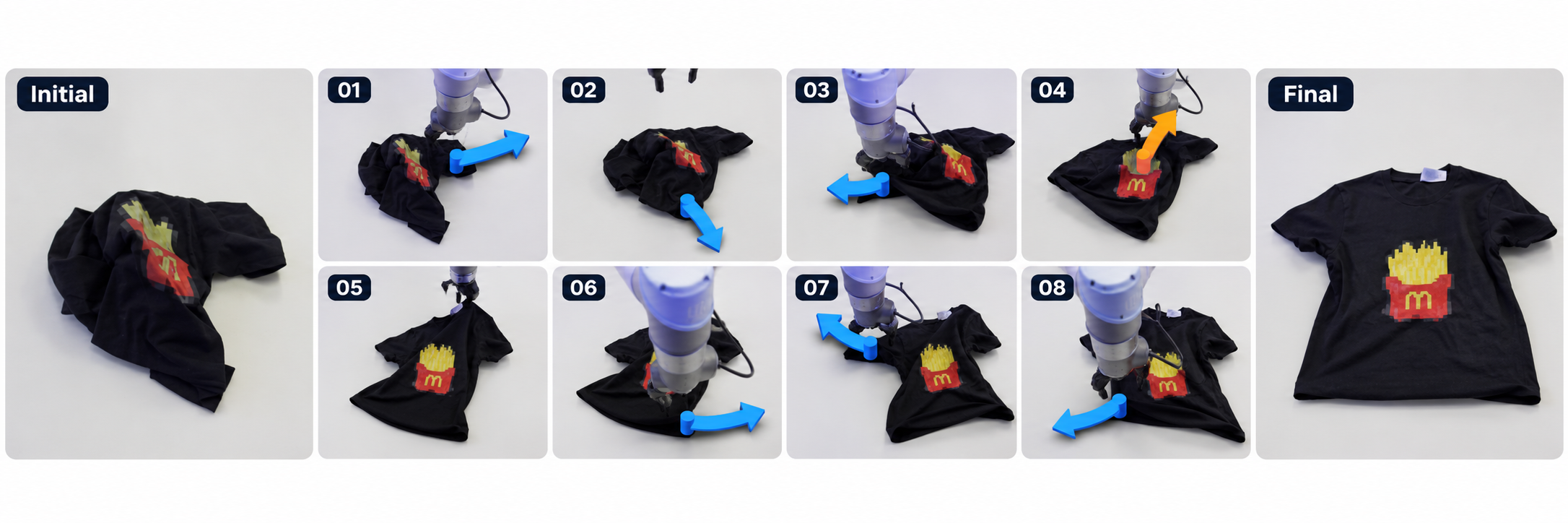}
    \caption{The real-world garment unfolding task in this paper.
    A representative execution sequence showing a crumpled
    T-shirt (left), eight successive robot manipulations
    (middle), and the final unfolded configuration (right).
    Action arrows indicate projected grasp-to-target
    directions, while transition arrows indicate the
    progression of the sequence.}
    \label{fig:task}
\end{figure*}

\label{sec:introduction}

Garment manipulation has long served as a canonical testbed for evaluating the capabilities of robotic manipulation systems. Over the past few years, deep neural networks and learning-based methods have made substantial progress in robotic garment manipulation, enabling cloth unfolding and folding through either learning from demonstrations or reinforcement learning~\cite{ha2022flingbot,lin2022vcd,gao2025flip,gao2026vla}. However, acquiring these capabilities often requires task-specific training data collected through either simulation or physical demonstrations, or requires tedious simulation environment construction and heavy reinforcement learning training. For example, it requires six weeks to train a robot system to reliably fold towels in a fixed scene~\cite{dyna2025dyna1}. The high data collection and training costs motivate approaches that can draw on broad prior knowledge to perform manipulation with less task-specific supervision. %

Recent advances in powerful vision-language agents, such as GPT-6 Astra~\cite{openai2026gpt6astra} and Claude Fable~\cite{anthropic2026claudefable}, have opened up a promising direction for agentic robot manipulation without task-specific data collection or large-scale training. Drawing on broad visual and semantic priors, these systems interpret observations, reason about task objectives, and translate high-level instructions into executable robot behaviors, and have shown strong zero-shot performance on diverse robot manipulation tasks including pick-and-place~\cite{fu2026cap,lu2026aspire}, mobile manipulation~\cite{huang2026rax}, simple deformable object manipulation~\cite{raval2024gptfabric,deng2026clasp}, and non-prehensile manipulation~\cite{liu2026rapid} tasks. However, these methods remain limited when facing more complex tasks such as real-world garment unfolding (Figure~\ref{fig:task}),  where self-occlusion obscures garment configurations and complex deformation and contact dynamics make action outcomes difficult to predict~\cite{lin2022vcd}. In these tasks, the strong semantic reasoning ability from agents does not necessarily translate into reliable physical interaction. Consequently, an agent may correctly identify what needs to be achieved yet struggle to determine which grasp and motion will produce the desired effect, leading to inefficient exploration and repeated failures.

A promising way to bridge this gap is to equip agents with capable manipulation skills that directly connect observable garment configurations with appropriate actions, encapsulating the perceptual and physical knowledge needed to translate semantic reasoning into effective behavior. Some existing works have explored several complementary routes: CaP-X~\cite{fu2026cap} demonstrates the benefits of human-designed perception and control skills, ASPIRE~\cite{lu2026aspire} discovers reusable skills through iterative refinement across simulated tasks, and RAX~\cite{huang2026rax} consolidates online interaction into executable manipulation programs. However, extending these approaches to real-world garment unfolding presents substantial challenges. Handcrafted skills are difficult to design for the diversity of garment configurations and their complex dynamics, while simulation-based discovery is constrained by the cost and fidelity of modeling fabric deformation, friction, and self-contact. Moreover, online exploration guided by an agent's existing understanding of action consequences may repeatedly refine familiar strategies while overlooking useful physical effects it does not yet anticipate. This raises a central question: how can agents efficiently discover reusable skills from effects beyond their original expectations?

To answer this question, we introduce \name, a generalizable skill discovery framework that uses \mbox{action--effect mining} to extract reusable garment unfolding skills from an agent's own exploratory interactions. Our central insight is that discrepancies between the agent's recorded intentions and the observed physical effects of its actions can reveal reusable manipulation strategies. For example, as shown in Figure~\ref{fig:teaser}, pulling the right sleeve outward unexpectedly makes the far side unfold too. This interaction suggests a reusable strategy for unfolding far side garment parts by manipulating the nearby sleeve.

To discover such skills, we first collect the agent's zero-shot unfolding interactions with a single T-shirt and record a language description of its intention before each step. A coding agent then compares these intentions with subsequent observations to identify unexpected action--effect relationships. However, surprising outcomes may reflect incidental events and do not necessarily constitute reusable skills. We therefore construct a failure library from observations where the agent repeatedly becomes stuck and assess candidate effects against these unresolved configurations. The coding agent reasons about whether each effect could help resolve these failures, retaining promising candidates and consolidating them into skill Markdown files that specify applicability conditions and corresponding manipulation actions. Candidates without an identified use are discarded. To broaden the experience available for mining, we also deliberately select actions beyond the agent's highest-ranked candidates during exploration, reducing repeated reliance on locally preferred behaviors and exposing a wider range of physical effects.

We evaluate \name\ on eight real-world T-shirts varying in size, material, and appearance, using one garment for skill discovery and seven unseen garments for evaluation. Without further adaptation, \name\ achieves a 93.3\% unfolding success rate across unseen garments, substantially outperforming the zero-shot base agent (52.4\%). Notably, under challenging manual resets, \name\ improves the success rate from 28.6\% to 85.7\%, while achieving 97.1\% under automatic resets. These results demonstrate the effectiveness of action--effect mining in discovering reusable manipulation skills and their generalizability across different garment instances.

\section{Related Work}
\label{sec:related_work}

\paragraph{Learning-based garment manipulation.}\mbox{}\\*
Learning-based methods acquire garment manipulation capabilities through action policies and transferable visual representations. FlingBot~\cite{ha2022flingbot} learns dynamic actions for unfolding, while Cloth Funnels~\cite{canberk2023clothfunnels} combines dynamic and quasi-static primitives for garment canonicalization. SpeedFolding~\cite{avigal2022speedfolding} and UniFolding~\cite{xue2023unifolding} advance efficient bimanual folding and unified unfolding--folding policies.  UniGarmentManip~\cite{wu2024unigarmentmanip} transfers manipulation points through dense visual correspondences, and BiFold~\cite{barbany2025bifold} adapts pretrained vision--language representations for language-conditioned folding. These approaches demonstrate strong manipulation capabilities and cross-garment generalization through task-specific policy or representation learning. In contrast, \name\ acquires reusable skills from an agent's own physical interactions while keeping the underlying model frozen.

\paragraph{Agentic robot manipulation.}
Agentic systems use foundation models to interpret observations and generate robot behaviors through perception and control tools, as exemplified by CaP-X~\cite{fu2026cap}. For garment manipulation, GPT-Fabric~\cite{raval2024gptfabric} generates smoothing and folding actions using pretrained models, while CLASP~\cite{deng2026clasp} connects semantic keypoints and high-level planning with predefined manipulation skills. Beyond action generation, DROC~\cite{zha2024droc} distills reusable knowledge from language corrections, ASPIRE~\cite{lu2026aspire} discovers skills through iterative program refinement, and RAX~\cite{huang2026rax} consolidates online exploration into executable robot programs. PhysicalRSI~\cite{physicalrsi2026} and HexaShell~\cite{gao2026hexashell} further demonstrate how execution experience can improve robotic skills and control procedures. Other works also explore and evaluate agentic methods for diverse manipulation tasks~\cite{gao2026maniladder}. Our contribution is a targeted mechanism for skill discovery: \name\ mines discrepancies between intended and observed physical effects, selects unexpected action--effect relationships according to their relevance to recurring failures, and consolidates them into observation-conditioned skills for real-world garment unfolding.

\paragraph{Intrinsic Motivation and Affordance Learning.}\mbox{}\\*
Curiosity-driven reinforcement learning encourages exploration through intrinsic rewards based on prediction errors or state novelty~\cite{pathak2017curiosity,burda2019rnd}. Hindsight Experience Replay (HER) reuses interactions by relabeling achieved goals for policy learning~\cite{andrychowicz2017hindsight}, and has been applied to dynamic cloth manipulation~\cite{jangir2020dynamiccloth}. Affordance learning studies object--action--effect relationships for prediction and planning~\cite{montesano2008learning}. Prior work discovers effect categories through autonomous interaction and learns affordance predictors for goal-directed planning~\cite{ugur2011goal}. More recently, foresightful dense visual affordances have been developed for multi-step deformable object manipulation, including cloth unfolding~\cite{wu2023foresightful}. These studies demonstrate the value of learning from interaction outcomes. In contrast, \name\ does not optimize policies through intrinsic rewards or goal relabeling, nor train task-specific action--effect predictors. Instead, it identifies physical effects overlooked in an agent's recorded pre-execution intentions, evaluates their relevance to recurring manipulation failures, and consolidates them into reusable, structure-conditioned manipulation skills without updating the base agent.

\section{Method}
\label{sec:method}

\begin{figure*}[t]
    \centering
    \includegraphics[width=\textwidth]{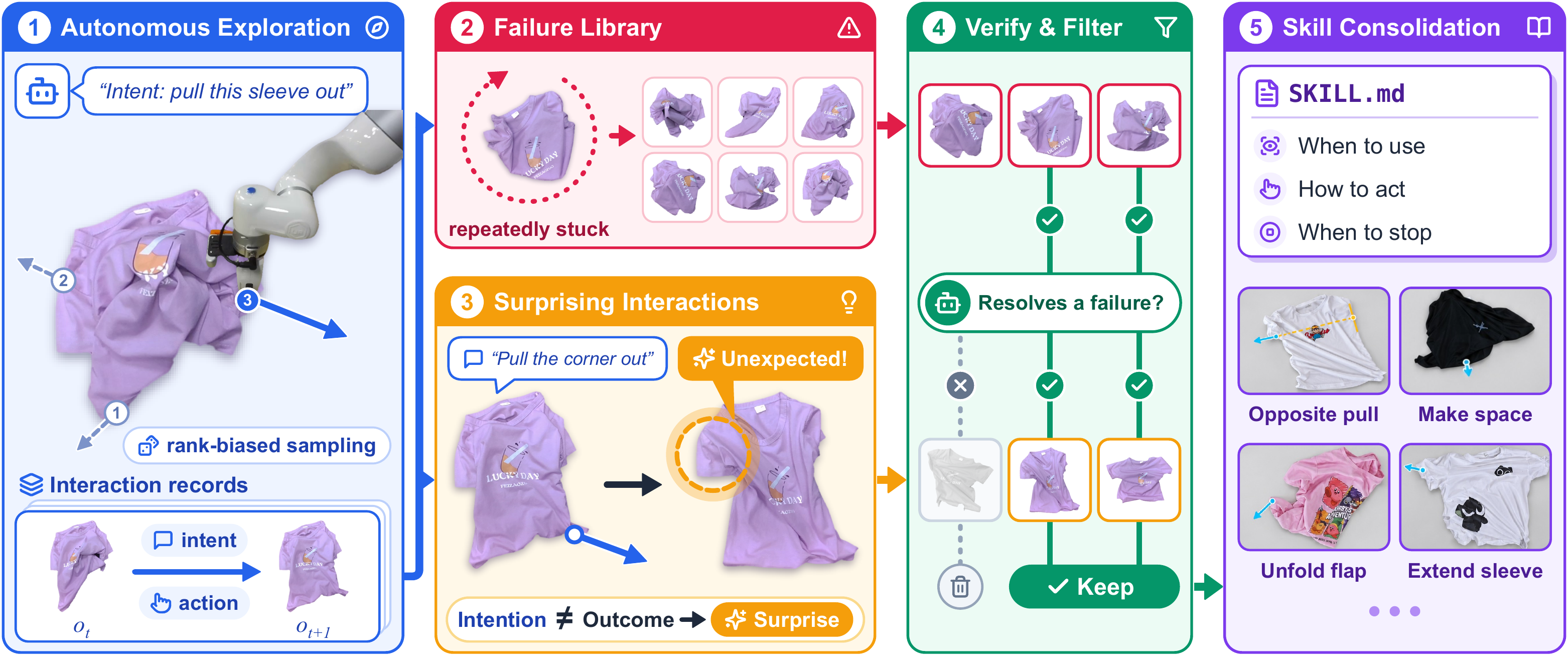}
    \caption{\textbf{Overview of the \name\ framework.} We only use one T-shirt for skill acquisition.
    \textbf{(1) Autonomous exploration.} The base agent states an intention and proposes ranked actions (numbered arrows). Rank-biased sampling picks one (solid arrow), so lower-ranked actions also get tried. Each step is saved as an interaction record: image before, intention, action, image after.
    \textbf{(2) Failure library.} The coding agent collects the states where the robot is repeatedly stuck: it keeps acting but nothing improves.
    \textbf{(3) Surprising interactions.} It also compares each intention with what actually happened. Here the agent meant to pull the corner out, but another part of the shirt also opened (orange circle). Such an unanticipated effect is a \emph{surprise}.
    \textbf{(4) Verify \& filter.} A surprise (bottom row) is kept only if it could resolve a failure (top row); otherwise it is discarded (faded).
    \textbf{(5) Skill consolidation.} Kept surprises that resolve similar failures are merged into one \texttt{SKILL.md}: when to use, how to act, when to stop.}
    \label{fig:overview}
\end{figure*}

We focus on real-world garment unfolding tasks where a robot system should use pick-and-place skills to unfold a randomly initialized T-shirt on the desk. We use an agentic system to do this, where a VLM agent will observe the scene, think about the next step, and control the robot to perform the actions. In this section, we first introduce the problem setup, then introduce the different stages of \name. Figure~\ref{fig:overview} illustrates the overall framework. The complete procedure is given as pseudocode in Algorithm~\ref{alg:skillgem} (Appendix~\ref{app:algorithm}). The prompts of both agents and the full text of the discovered skills are provided in Appendices~\ref{app:prompts} and~\ref{app:skills}.

\begin{figure}[t]
    \centering
    \includegraphics[width=\linewidth]{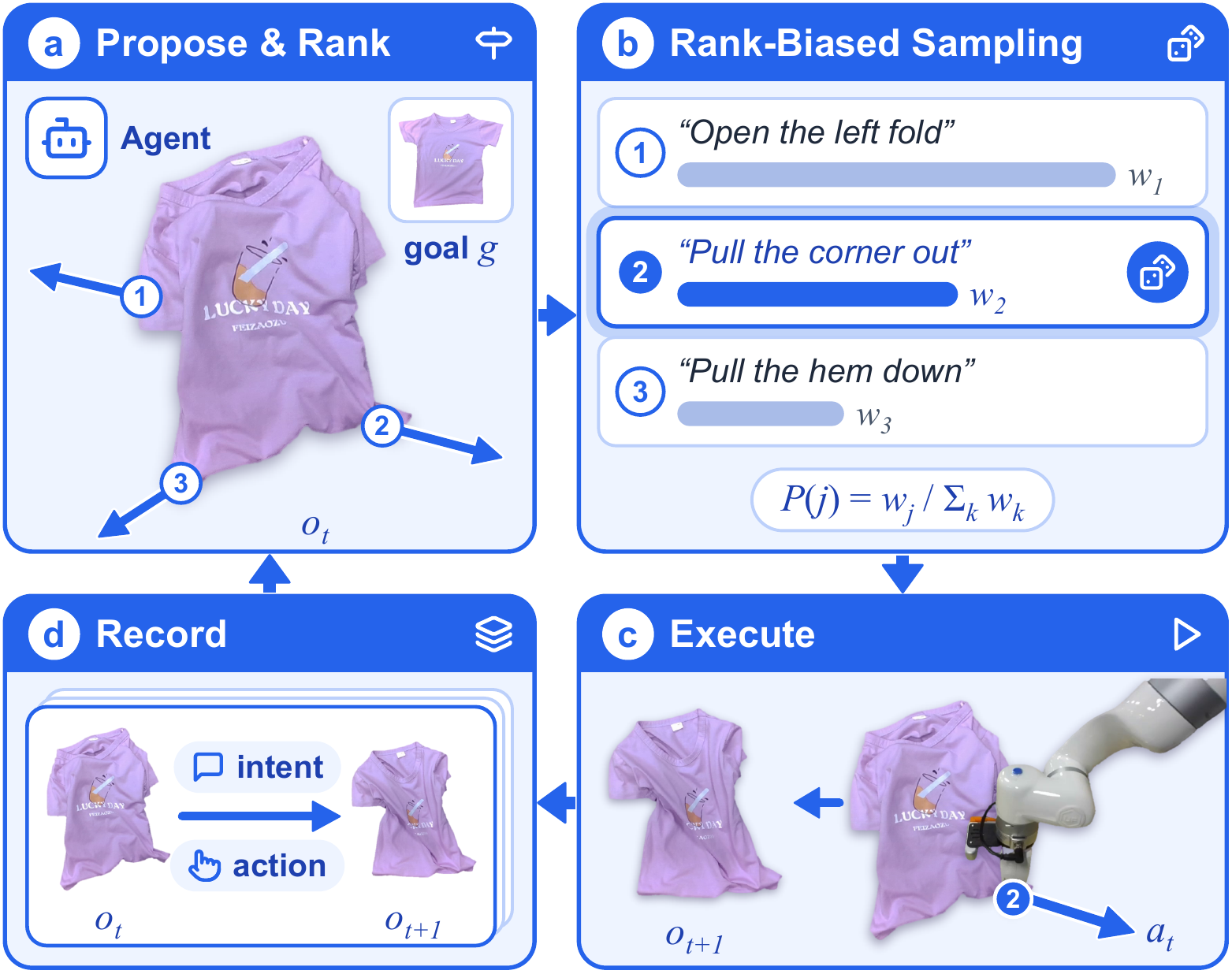}
    \caption{\textbf{Diversity-oriented exploration in \name.}
    (a) From the current image $o_t$ and the goal $g$, the base agent proposes three ranked actions, each with an intention.
    (b) The agent also gives each action a weight $w_j$ (bar length); one action is drawn with probability proportional to its weight, so it is not always the top-ranked one. Here the second is drawn.
    (c) The robot executes it and a new image $o_{t+1}$ is taken.
    (d) The step is saved as an interaction record, and the loop repeats.}
    \label{fig:exploration}
\end{figure}

\subsection{Problem Formulation}
\label{sec:method:setup}

We consider an embodied agent performing real-world garment unfolding under partial observability. At each step $t$, the agent receives an RGB observation $o_t$ of the underlying garment state $x_t$ and a goal image $g$ depicting the desired configuration. The task aims to achieve a coarsely unfolded garment, with both sleeves extended outward and no substantial folds or self-occlusion, while allowing minor wrinkles and positional misalignment.

Given the current observation and goal image, the base agent generates a manipulation action $a_t$ and records its pre-execution intention $i_t$, describing the expected physical effect. After execution, the agent receives a new observation $o_{t+1}$. Each interaction is recorded as
\begin{equation}
    e_t=(o_t,i_t,a_t,o_{t+1}).
    \label{eq:interaction_record}
\end{equation}
Given the interaction history $\mathcal{D}=\{e_t\}_{t=1}^{N}$, \name\ aims to discover reusable manipulation skills $\mathcal{S}=\{s_k\}_{k=1}^{M}$ by analyzing the relationships between intended and observed physical effects. These skills subsequently guide the base agent's decisions without retraining the agent or modifying the robot control interface.

\subsection{Exploration and Failure Collection}
\label{sec:exploration_failure}

Manipulation agents typically favor actions expected to produce better outcomes, which may lead to repetitive behaviors and recurring failures. To broaden the physical experience available for skill discovery, \name\ introduces diversity-oriented autonomous exploration, allowing lower-ranked action candidates to be executed, as illustrated in Fig.~\ref{fig:exploration}.

Given the current observation $o_t$ and goal image $g$, the base agent proposes and ranks $K_t$ candidate actions, each associated with an anticipated physical effect $i_t^{(j)}$ and a positive weight $w_j$. The weight is output by the agent itself, as a number expressing how much it expects the candidate to help. Rather than always selecting the highest-ranked action, \name\ uses rank-biased sampling, drawing a candidate according to
\begin{equation}
    \label{eq:rank_sampling}
    P(J_t=j)=
    \frac{w_j}{\sum_{k=1}^{K_t}w_k},
    \qquad
    w_1\geq w_2\geq\cdots\geq w_{K_t}>0,
\end{equation}
where $J_t$ denotes the selected action rank and $w_j$ is the weight that the agent assigned to its $j$-th ranked candidate at step $t$. The weights are therefore not fixed constants: they are produced anew at every step, together with the candidates. This preserves opportunities to explore lower-ranked actions while prioritizing higher-ranked candidates.

The selected action is executed through the robot control interface, and the resulting interaction is stored as an interaction record in the experience dataset $\mathcal{D}$. After data collection, a coding agent analyzes the recorded trajectories offline to identify recurring manipulation difficulties and configurations where the base agent makes limited progress, i.e., where the robot is repeatedly stuck: the same configuration persists for several steps without progress, or recurs across episodes while the actions used there keep failing. These challenging states form a failure library $\mathcal{F}$, which provides targeted discovery objectives for subsequent action--effect mining.

\subsection{Action--Effect Mining}
\label{sec:method:action_effect_mining}

In deformable manipulation, actions may produce useful physical effects beyond the agent's original intention. To discover such overlooked effects, \name\ uses the recorded pre-execution intentions and observed physical outcomes as its central discovery signal. Guided by the challenging configurations in the failure library $\mathcal{F}$, a coding agent analyzes the interactions in the experience dataset $\mathcal{D}$ offline.

\paragraph{Semantic Effect Representation.}
We represent an observable physical effect as
\begin{equation}
    \phi=(r,p,\delta),
    \label{eq:semantic_effect}
\end{equation}
where $r$ denotes a visually grounded garment region, $p$ represents an observable property, and $\delta$ describes its qualitative change. For example, $(\text{left sleeve},\text{exposure},{\uparrow})$ indicates increased visibility of the left sleeve.

\paragraph{Intention--Outcome Comparison.}
For each interaction $e_t=(o_t,i_t,a_t,o_{t+1})$, the coding agent compares the original intention $i_t$ with the physical changes observed between $o_t$ and $o_{t+1}$. Effects that occur but were not explicitly anticipated in the original intention are identified as candidate action--effect relationships; we call such an effect a \emph{surprise}, and the interaction that produced it a surprising interaction. Both successful and unsuccessful interactions are considered, as useful effects may arise even when the intended outcome is not achieved.

\begin{figure}[!t]
    \centering
    \includegraphics[width=\linewidth]{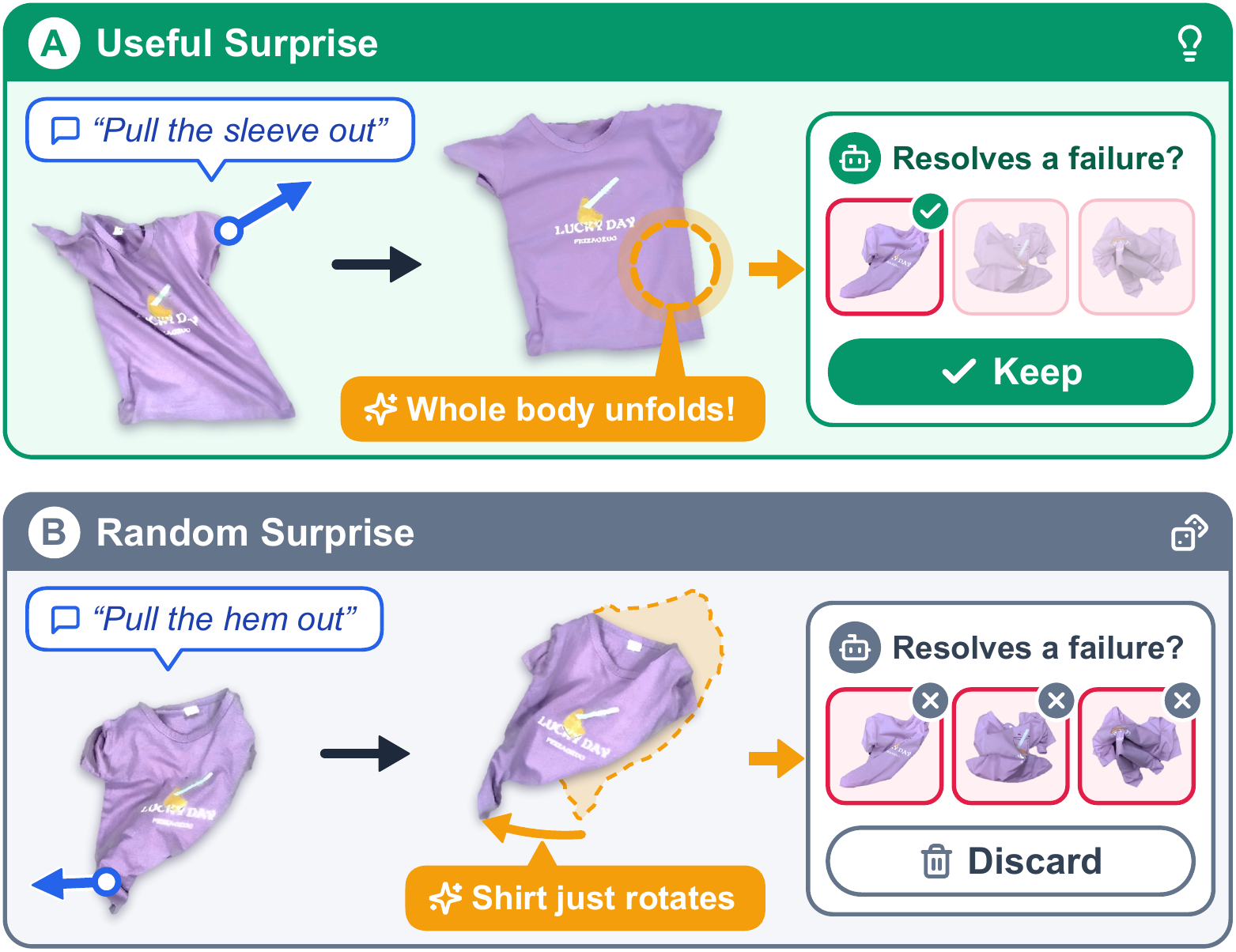}
    \caption{\textbf{Not every surprise is a skill.}
    In both examples, the action has an effect that the agent did not expect.
    (A) \emph{Useful surprise}: the agent only wanted to pull the sleeve out, but the whole body unfolded as well. This solves a state in which the robot used to get stuck, so it is kept.
    (B) \emph{Random surprise}: the agent wanted to pull the hem out, but the shirt only rotated. This solves none of these states, so it is discarded.
    Blue arrows indicate executed actions; the dashed outline in (B) marks the previous garment pose.}
    \label{fig:surprise_filter}
\end{figure}

\paragraph{Failure-Guided Effect Selection.}
Not every unexpected effect provides a reusable manipulation strategy. The coding agent evaluates whether each candidate effect could help resolve the difficulties identified in $\mathcal{F}$. As illustrated in Fig.~\ref{fig:surprise_filter}, this verify-and-filter step keeps a \emph{useful surprise}, which resolves a failure, together with its executed action and supporting interaction evidence, and discards a \emph{random surprise}, which resolves none.

\subsection{Skill Extraction and Deployment}
\label{sec:method:skill_deployment}

\paragraph{Observation-Conditioned Skill Extraction.}\mbox{}\\*
\name\ abstracts valuable action--effect relationships discovered through Action--Effect Mining into reusable manipulation skills. Based on successful and unsuccessful historical interactions, the coding agent identifies the applicability conditions, manipulation strategies, target physical effects, and supporting evidence of each skill. We represent a skill as
\begin{equation}
    s_k=(c_k,\sigma_k,\phi_k,\mathcal{E}_k),
    \label{eq:skill_record}
\end{equation}
where $c_k$ denotes visually grounded applicability conditions, $\sigma_k$ specifies the manipulation strategy, $\phi_k$ represents the target physical effect, and $\mathcal{E}_k$ contains supporting historical evidence and known limitations. In the \texttt{SKILL.md} file, these four elements are the sections \emph{When to use}, \emph{How to act} together with \emph{When to stop}, \emph{Target effect}, and \emph{Evidence}, respectively.

Rather than storing instance-specific action coordinates, \name\ abstracts manipulation experiences into algorithms that are independent of individual garment instances. These algorithms rely on observable garment structures, such as fold lines, free edges, and spatial relationships between garment regions, to determine grasp locations, manipulation directions, and stopping conditions. In the final skill consolidation step, the coding agent merges candidate skills addressing similar challenging configurations, identifying common manipulation principles while preserving their applicability constraints.

By transforming specific physical interactions into structure-conditioned manipulation rules, \name\ enables skills to be instantiated from new visual observations, supporting transfer across garments with different sizes, colors, and materials.

\paragraph{Skill Integration and Deployment.}
After skill extraction, \name\ integrates the acquired skill library $\mathcal{S}$ into the base agent's existing skill environment without introducing an additional skill selection model.

At each manipulation step, the base agent makes a decision based on the current RGB observation $o_t$, goal image $g$, and available skill descriptions. The agent determines whether the current garment configuration satisfies the applicability conditions of an available skill and, when appropriate, instantiates its manipulation strategy from the current observation to generate a parameterized \texttt{lift\_pull\_place} command.

Skill discovery and deployment are temporally separated. During deployment, the agent neither reanalyzes historical trajectories nor updates the skill library. Each manipulation step requires only the current observation and a single agent decision. Throughout the process, the base agent's underlying reasoning components and robot control interface remain unchanged.

\section{Experiments}
\label{sec:experiments}

We conduct real-world robotic experiments to investigate three research questions:

\textbf{(RQ1) Performance Improvement:}
To what extent does SkillGEM improve garment manipulation performance compared with the original base agent?

\textbf{(RQ2) Generalization:}
Can skills acquired from a single source garment generalize across garments with different sizes, colors, and fabric structures?

\textbf{(RQ3) Skill Discovery:}
How do diversity-oriented exploration, failure analysis, and action--effect mining contribute to the performance improvements?

\subsection{Experimental Setup}
\label{sec:exp:setup}

\begin{figure}[!htbp]
    \centering
    \includegraphics[width=\linewidth]{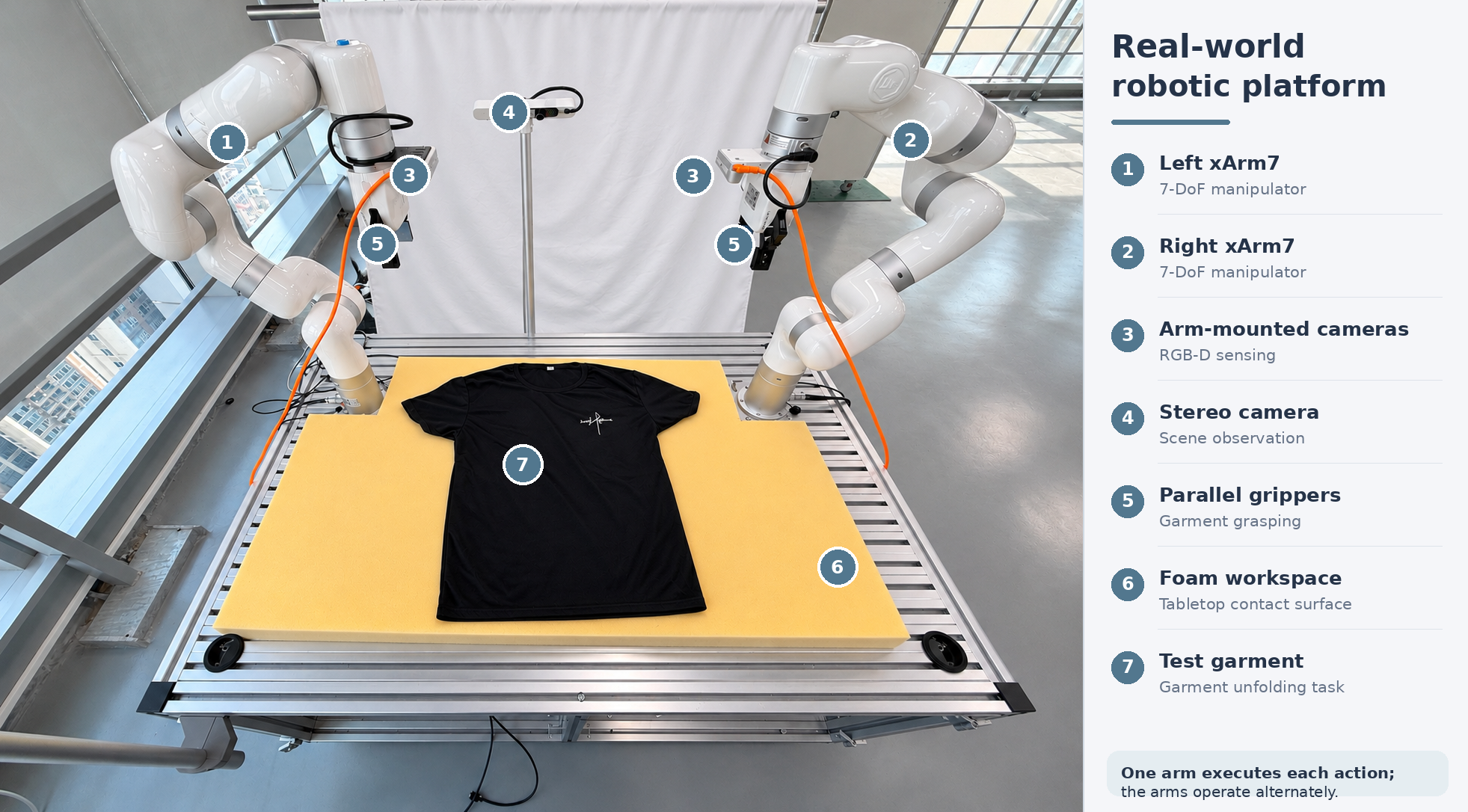}
    \caption{\textbf{Real-world robotic platform.}
    The experimental setup consists of two 7-DoF
    UFACTORY xArm7 manipulators positioned on
    opposite sides of a tabletop workspace,
    with one wrist-mounted camera on each arm and a
    third-person camera.}
    \label{fig:robotic_setup}
\end{figure}

\paragraph{Robotic Platform.}
We conduct experiments on a real-world dual-arm robotic platform consisting of two 7-DoF UFACTORY xArm7 manipulators positioned on opposite sides of a tabletop workspace. The platform has three cameras: a wrist-mounted Intel RealSense D435 camera on each arm, which captures the image frames, and a third-person ZED Mini stereo camera, which records the experiments. Manipulation actions are executed by one arm at a time, with the two arms operating alternately when handling larger garments. The experimental setup is shown in Fig.~\ref{fig:robotic_setup}.

At each manipulation step, the base agent receives an RGB observation $o_t$ of the current garment configuration, together with a goal image $g$ depicting the desired unfolded configuration. The observation is a top-down view of the garment. Once an arm has completed an action, a new top-down image is captured and serves as the next observation $o_{t+1}$. The RGB observation provides the visual reference for predicting manipulation actions.

\begin{figure}[!b]
    \centering
    \includegraphics[width=\linewidth]{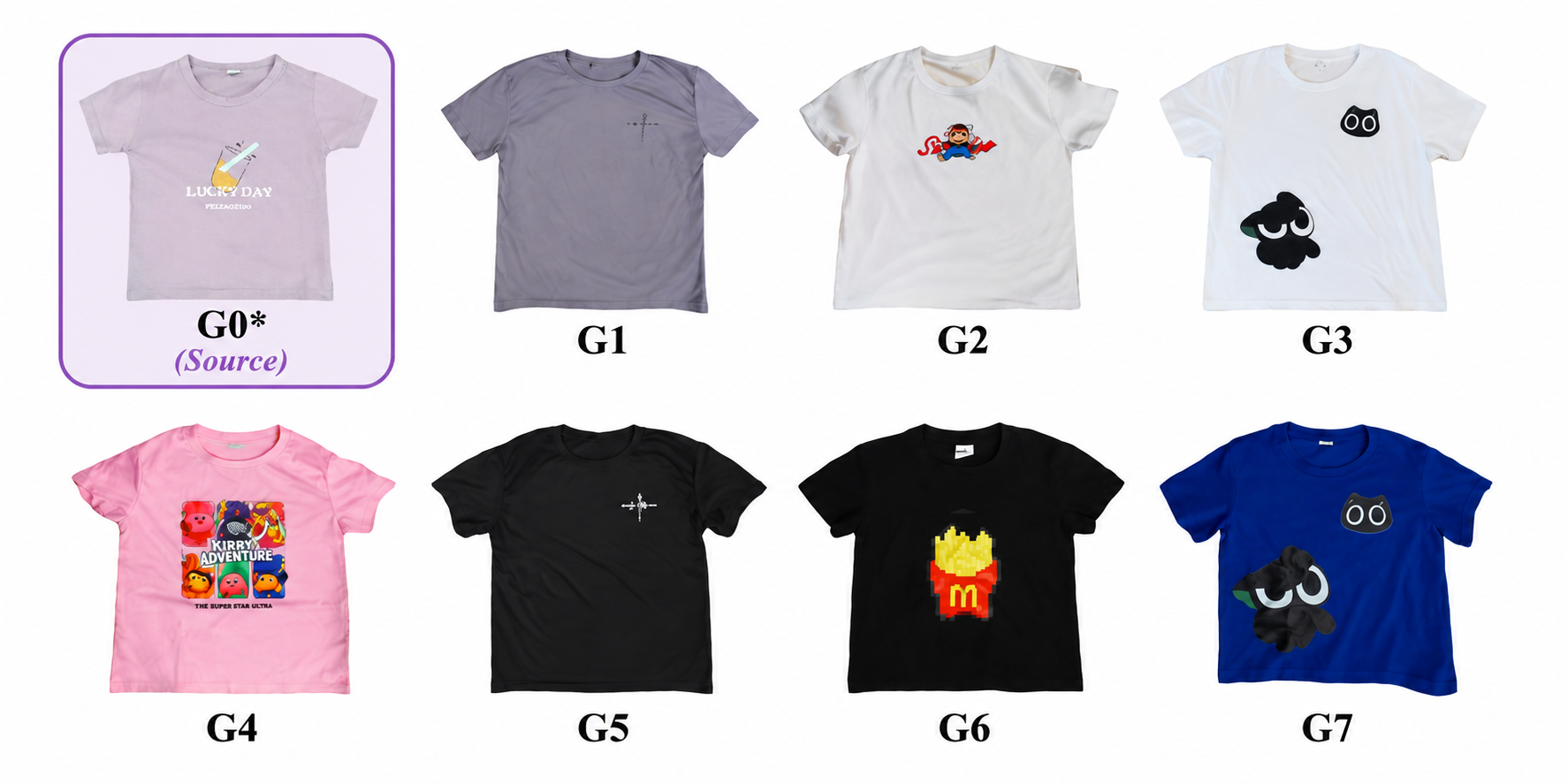}
    \caption{\textbf{Garments used for skill acquisition and evaluation.}
    G0 is the small source garment.
    G1--G7 are unseen evaluation garments varying in color and fabric structure.
    G1, G2, G4, and G5 are large; G3 is medium-sized;
    and G6 and G7 are small.}
    \label{fig:garment_set}
\end{figure}

\begin{figure*}[!t]
    \centering
    \includegraphics[
    width=0.9\textwidth,
    height=0.34\textheight,
    keepaspectratio]{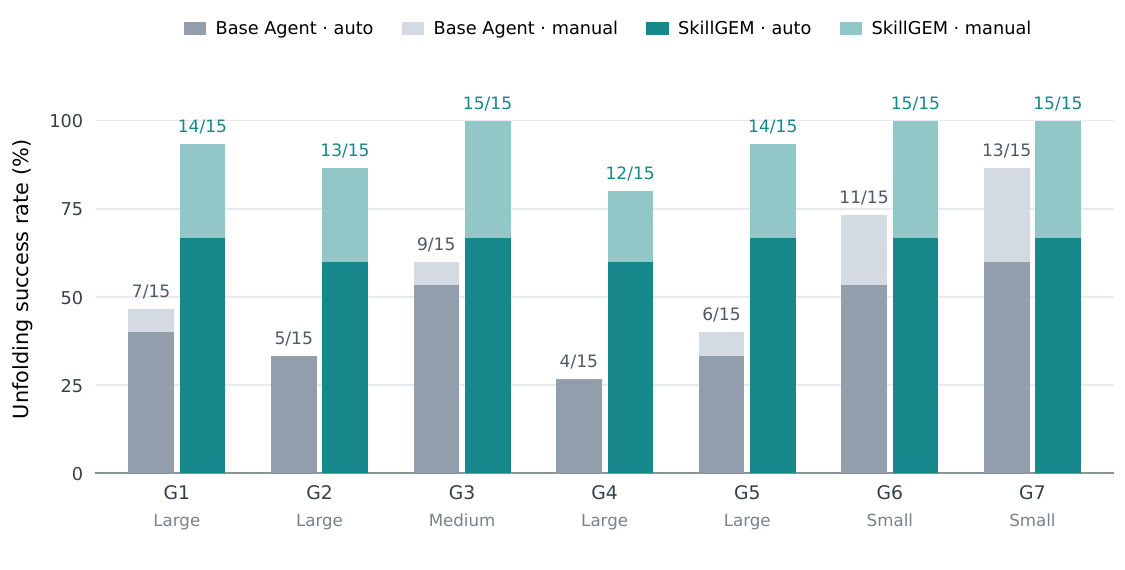}
    \caption{\textbf{Cross-garment generalization on seven unseen garments.}
    Gray and teal bars denote the zero-shot base agent and SkillGEM, respectively. Dark and light segments show successful Automatic and Manual Reset episodes, each normalized by the total of 15 trials (10 Automatic and 5 Manual) per garment. Labels above the bars report total successes; garment sizes appear below.}
    \label{fig:unfolding}
\end{figure*}

Each manipulation action is parameterized as
\begin{equation}
    a_t=(\mathbf{p}_t^{g},\mathbf{p}_t^{q},\eta_t),
    \label{eq:action}
\end{equation}
where $\mathbf{p}_t^{g},\mathbf{p}_t^{q}\in\mathbb{R}^{2}$ denote the grasp and target points in the observation image, respectively, and $\eta_t$ contains additional execution parameters, such as lifting height. A calibrated \texttt{lift\_pull\_place} interface converts the predicted action into robot motions using the existing motion planner and safety checks.

Both the base agent and the offline coding agent are instantiated with GPT-6 Astra using high reasoning effort. The underlying agent configuration and robot controllers remain unchanged throughout the experiments. Additional implementation details are given in Appendix~\ref{app:implementation}.

\paragraph{Garment Set and Evaluation Protocol.}

After skill acquisition on G0, the skill library is frozen and evaluated on seven unseen garments (G1--G7), as shown in Fig.~\ref{fig:garment_set}. An episode is considered successful when both sleeves extend outward and the garment body is broadly spread, without substantial folds or severe wrinkles. Minor local wrinkles are permitted.

We adopt two initialization protocols. In \emph{Automatic Reset}, the robot lifts the garment near its center and randomly releases it onto the table. In \emph{Manual Reset}, a human further introduces challenging folds and self-occlusions, including fabric layers tucked underneath the garment. We run 10 Automatic and 5 Manual episodes per garment (105 per method across G1--G7). The maximum action budget is 12 steps for small garments and 20 steps for medium-sized and large garments.

\paragraph{Evaluation Metrics.}
We measure unfolding success at the episode level.

\subsection{Cross-Garment Unfolding}
\label{sec:exp:unfolding}

\paragraph{Source-Garment Performance.}
We first evaluate SkillGEM on the source garment G0, which was used for skill acquisition. SkillGEM achieves 15/15 successful episodes (10/10 Automatic, 5/5 Manual), compared with 13/15 (9/10 Automatic, 4/5 Manual) for the zero-shot base agent. This demonstrates that the acquired skills improve manipulation performance on the source garment.

\paragraph{Cross-Garment Generalization.}
We further evaluate the fixed skill library on seven unseen garments (G1--G7), without additional skill acquisition or adaptation. As shown in Fig.~\ref{fig:unfolding}, SkillGEM achieves 98/105 (93.3\%) successes, substantially outperforming the zero-shot baseline at 55/105 (52.4\%). The improvement is particularly pronounced under Manual Reset, where success increases from 10/35 (28.6\%) to 30/35 (85.7\%).

Both methods perform relatively well on smaller garments (G6--G7). In these cases, even an action intended only to unfold a visible sleeve can displace the garment and inadvertently expose occluded regions, contributing to the zero-shot agent's success. In contrast, larger garments (G1, G2, G4, and G5) remain more challenging. All seven SkillGEM failures occur on these larger garments, with five under Manual Reset, highlighting the difficulty of manipulating larger fabric structures with complex folds and occlusions. Representative unfolding sequences for every evaluation garment are shown in Appendix~\ref{sec:cross_garment_sequences}.

\begin{figure*}[!t]
    \centering
    \includegraphics[width=0.68\textwidth]{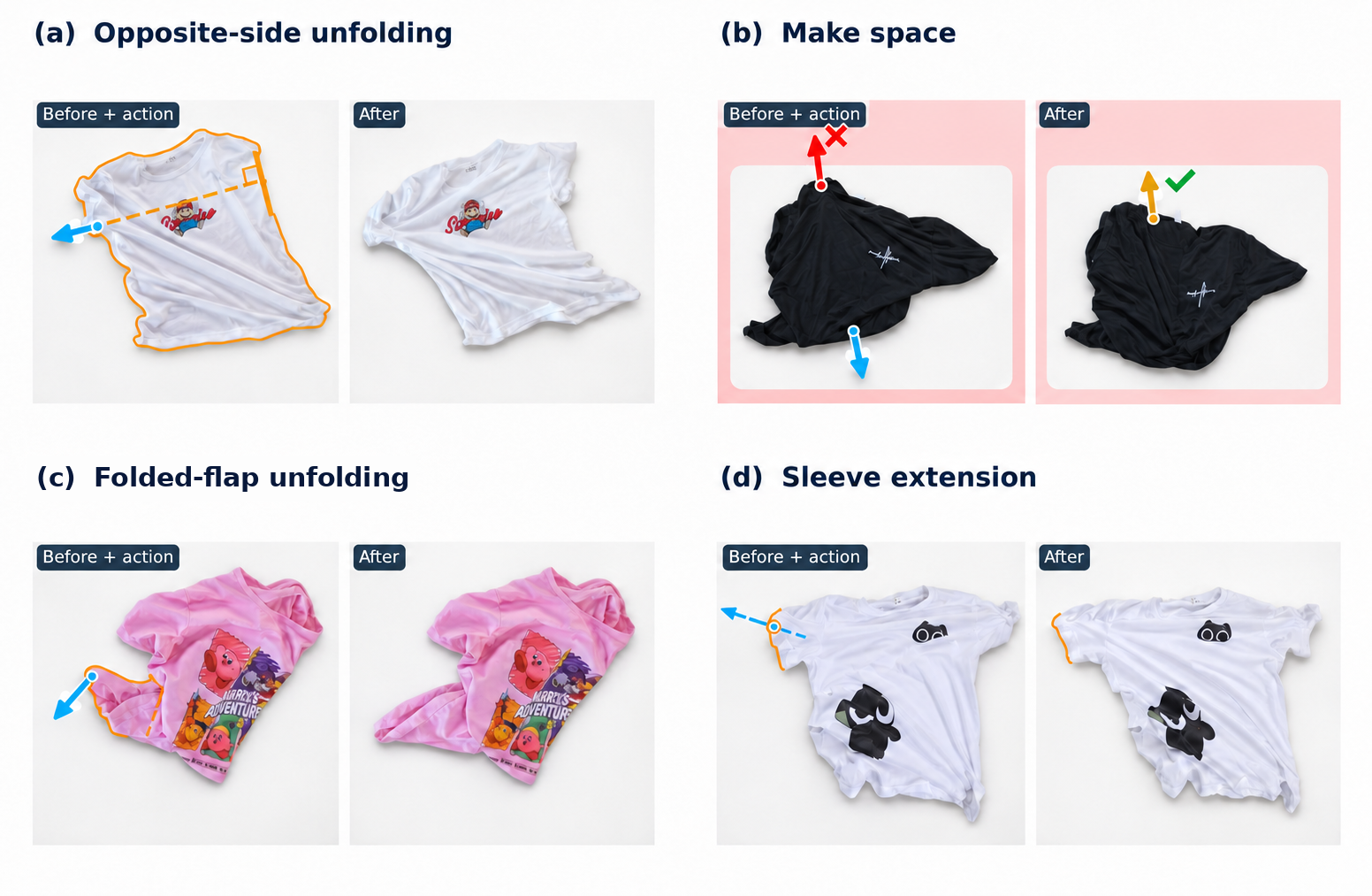}
    \caption{\textbf{Examples of manipulation skills discovered by SkillGEM.}
    (a) Opposite-side unfolding.
    (b) Make space.
    (c) Folded-flap unfolding.
    (d) Sleeve extension.
    Blue arrows indicate manipulation directions.}
    \label{fig:skill_examples}
\end{figure*}

\subsection{Qualitative Analysis of Discovered Skills}
\label{sec:exp:qualitative}

Fig.~\ref{fig:skill_examples} presents the four skills discovered by SkillGEM. These skills address different manipulation challenges, including concealed garment regions, workspace constraints, folded fabric layers, and retracted sleeves. Rather than memorizing instance-specific grasp coordinates, the discovered skills specify manipulation strategies based on observable garment structures and spatial relationships. These examples illustrate how SkillGEM transforms physical interaction experiences into reusable, observation-conditioned manipulation procedures. The complete skill descriptions are given in Appendix~\ref{app:skills}.

\subsection{Skill Discovery Ablation}
\label{sec:ablation}

We ablate failure-guided analysis (Fail.) and action--effect mining (A/E) using the same G0 interaction data. Only the acquired skill library differs, while the deployment configuration remains fixed. \emph{w/o A/E} extracts strategies from failures without intention--outcome comparison, whereas \emph{w/o Failure} mines discrepancies without failure-guided filtering. The prompt of each variant is listed in Appendix~\ref{app:prompts}.

\begin{table}[t]
\centering
\caption{\textbf{Skill discovery ablation on G0.}
Five episodes per variant. Skills: invoked / library size; a skill counts as invoked if it is used at least once in the five episodes.}
\label{tab:ablation}
\footnotesize
\setlength{\tabcolsep}{2pt}
\renewcommand{\arraystretch}{1.15}
\begin{tabular}{@{}lcccccc@{}}
\toprule
Variant & Fail. & A/E & Skills & Success $\uparrow$ & Steps $\downarrow$ & IoU $\uparrow$ \\
\midrule
No Discovery & N & N & 0/0   & 1/5 & 12.0 & 0.52 \\
w/o A/E      & Y & N & 10/15 & 1/5 & 8.8  & 0.56 \\
w/o Failure  & N & Y & 8/14  & 2/5 & 10.2 & 0.68 \\
Full SkillGEM     & Y & Y & 4/4   & \textbf{4/5} & \textbf{5.2} & \textbf{0.84} \\
\bottomrule
\end{tabular}
\end{table}

To better assess the utility of discovered skills, we deliberately construct more challenging initial configurations than those in the previous unfolding evaluation. This reduces incidental successes from unconstrained manipulation and makes performance differences among skill libraries more distinguishable. 
Each variant is evaluated over five manually reset episodes with a 12-action budget, with episodes terminated early upon execution errors. We report success, executed steps, and final shape-IoU, i.e., the intersection-over-union between the final garment shape and the shape of the fully unfolded garment after spatial alignment.

\begin{figure}[!b]
    \centering
    \includegraphics[width=\linewidth]{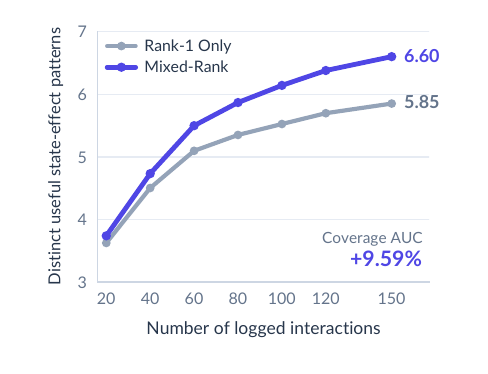}
    \caption{\textbf{Exploration diversity analysis.}
    Expected coverage of useful state--effect patterns under
    matched initial-state distributions and equal sampling budgets.}
    \label{fig:exploration_coverage}
\end{figure}

As shown in Table~\ref{tab:ablation}, Full SkillGEM achieves 80\% success and 0.84 shape-IoU in only 5.2 steps on average, outperforming the no-skill agent (20\%, 0.52 IoU, 12.0 steps). Removing A/E reduces success to 20\% and IoU to 0.56, as the discovered skills mainly consist of generic failure-handling rules rather than strategies exploiting unexpected physical effects. Without failure-guided analysis, success reaches only 40\% with 0.68 IoU, as incidental effects may be retained without task-relevance filtering.

Notably, Full SkillGEM produces the smallest library (4 skills, all invoked), compared with 14--15 skills in the ablated variants. This highlights the complementary roles of A/E in discovering overlooked manipulation opportunities and failure analysis in selecting task-relevant skills.

In our preliminary comparison with \textbf{RAX}~\cite{huang2026rax}, we observed a similar limitation: its execution-feedback-driven refinement tended to preserve task-specific routines rather than extract transferable geometric manipulation principles. The highly variable and partially occluded garment configurations further challenged the synthesis of reliable executable policies.

\paragraph{Diversity-Oriented Exploration.}
We evaluate whether lower-ranked actions enrich the experience available for skill discovery. Using 374 real-world interaction records, we compare Rank-1 and Mixed-Rank experience pools under identical initial-state quotas and sampling budgets. We measure the expected coverage of distinct useful state--effect patterns through stratified sampling without replacement.

As shown in Fig.~\ref{fig:exploration_coverage}, Mixed-Rank covers 6.60 patterns compared with 5.85 for Rank-1 Only at a budget of 150 sampled records, with a 9.59\% higher coverage AUC over budgets of 20--150. These results suggest that lower-ranked actions provide complementary physical experience for skill discovery, although the observed advantage is sensitive to stricter rank matching.

\section{Conclusion}
\label{sec:conclusion}

We presented SkillGEM, an experience-driven agent harness that discovers reusable manipulation skills from real-world physical interactions. By comparing an agent's original intentions with observed physical outcomes, SkillGEM identifies useful action--effect relationships that may otherwise remain overlooked. Through diversity-oriented exploration, failure-guided analysis, and skill extraction, these relationships are transformed into observation-conditioned manipulation strategies.

Experiments on real-world garment unfolding demonstrate that skills acquired from a single source garment can be transferred across garments with different sizes, colors, and fabric structures. Importantly, SkillGEM enables skill acquisition and reuse without retraining the base agent or modifying the underlying robot control interface.

Our findings suggest that physical interactions provide valuable opportunities for agent improvement beyond conventional task-level success and failure feedback. We hope that this direction will encourage further research into experience-driven skill discovery for more general deformable object manipulation.

\FloatBarrier
\section*{LLM Usage Statement}

We used GPT-6 Astra as the base agent for robotic
manipulation, including visual reasoning, action generation,
and pre-execution intention recording. GPT-6 Astra was also used for offline interaction analysis
and reusable skill discovery. Both agent roles used high
reasoning effort.

OpenAI ChatGPT and Codex were used to assist with research
discussion, code development, manuscript drafting, language
editing, and scientific figure preparation. Generative AI
tools were also used for visual editing and standardization
of selected figures.

The authors take full responsibility for the experimental
results, scientific claims, and final manuscript.

{\small
\bibliographystyle{ieeenat_fullname}
\bibliography{related_work_refs}

\begin{thebibliography}{29}
\providecommand{\natexlab}[1]{#1}
\providecommand{\url}[1]{\texttt{#1}}
\expandafter\ifx\csname urlstyle\endcsname\relax
  \providecommand{\doi}[1]{doi: #1}\else
  \providecommand{\doi}{doi: \begingroup \urlstyle{rm}\Url}\fi

\bibitem[Andrychowicz et~al.(2017)Andrychowicz, Wolski, Ray, Schneider, Fong,
  Welinder, McGrew, Tobin, Abbeel, and Zaremba]{andrychowicz2017hindsight}
Marcin Andrychowicz, Filip Wolski, Alex Ray, Jonas Schneider, Rachel Fong,
  Peter Welinder, Bob McGrew, Josh Tobin, Pieter Abbeel, and Wojciech Zaremba.
\newblock Hindsight experience replay.
\newblock In \emph{Advances in Neural Information Processing Systems}, 2017.

\bibitem[{Anthropic}(2026)]{anthropic2026claudefable}
{Anthropic}.
\newblock {Claude Fable 5 and Claude Mythos 5}.
\newblock \url{https://www.anthropic.com/news/claude-fable-5-mythos-5}, 2026.
\newblock Published: June 9, 2026.

\bibitem[Avigal et~al.(2022)Avigal, Berscheid, Asfour, Kr{\"o}ger, and
  Goldberg]{avigal2022speedfolding}
Yahav Avigal, Lars Berscheid, Tamim Asfour, Torsten Kr{\"o}ger, and Ken
  Goldberg.
\newblock {SpeedFolding}: Learning efficient bimanual folding of garments.
\newblock In \emph{2022 IEEE/RSJ International Conference on Intelligent Robots
  and Systems (IROS)}, 2022.

\bibitem[Barbany et~al.(2025)Barbany, Colom{\'e}, and
  Torras]{barbany2025bifold}
Oriol Barbany, Adri{\`a} Colom{\'e}, and Carme Torras.
\newblock {BiFold}: Bimanual cloth folding with language guidance.
\newblock In \emph{2025 IEEE International Conference on Robotics and
  Automation (ICRA)}, pages 5652--5659, 2025.

\bibitem[Burda et~al.(2019)Burda, Edwards, Storkey, and Klimov]{burda2019rnd}
Yuri Burda, Harrison Edwards, Amos Storkey, and Oleg Klimov.
\newblock Exploration by random network distillation.
\newblock In \emph{International Conference on Learning Representations}, 2019.

\bibitem[Canberk et~al.(2023)Canberk, Chi, Ha, Burchfiel, Cousineau, Feng, and
  Song]{canberk2023clothfunnels}
Alper Canberk, Cheng Chi, Huy Ha, Benjamin Burchfiel, Eric Cousineau, Siyuan
  Feng, and Shuran Song.
\newblock {Cloth Funnels}: Canonicalized-alignment for multi-purpose garment
  manipulation.
\newblock In \emph{2023 IEEE International Conference on Robotics and
  Automation (ICRA)}, 2023.

\bibitem[Deng et~al.(2026)Deng, Tang, Yu, Li, and Hsu]{deng2026clasp}
Yuhong Deng, Chao Tang, Cunjun Yu, Linfeng Li, and David Hsu.
\newblock {CLASP}: General-purpose clothes manipulation with semantic
  keypoints.
\newblock \emph{The International Journal of Robotics Research}, 2026.

\bibitem[{Dyna Team}(2025)]{dyna2025dyna1}
{Dyna Team}.
\newblock {Dynamism v1 (Dyna-1) Model: A Breakthrough in Performance and
  Production-Ready Embodied AI}.
\newblock \url{https://www.dyna.co/research/dyna-1}, 2025.
\newblock Accessed: November 16, 2026.

\bibitem[Fu et~al.(2026)Fu, Yu, El-Refai, Kou, Xue, Huang, Xiao, Wang, Niu, Li,
  et~al.]{fu2026cap}
Letian Fu, Justin Yu, Karim El-Refai, Ethan Kou, Haoru Xue, Huang Huang, Wenli
  Xiao, Guanzhi Wang, Dantong Niu, Fei-Fei Li, et~al.
\newblock {CaP-X}: A framework for benchmarking and improving coding agents for
  robot manipulation.
\newblock \emph{arXiv preprint arXiv:2603.22435}, 2026.

\bibitem[Gao et~al.(2025{\natexlab{a}})Gao, Liu, Chi, Huang, Fei, Hou, Zhang,
  Lin, Fang, and Shao]{gao2026vla}
Chongkai Gao, Zixuan Liu, Zhenghao Chi, Junshan Huang, Xin Fei, Yiwen Hou,
  Yuxuan Zhang, Yudi Lin, Zhirui Fang, and Lin Shao.
\newblock {VLA-OS}: Structuring and dissecting planning representations and
  paradigms in vision-language-action models.
\newblock In \emph{Advances in Neural Information Processing Systems}, pages
  136705--136736, 2025{\natexlab{a}}.

\bibitem[Gao et~al.(2025{\natexlab{b}})Gao, Zhang, Xu, Zhehao, and
  Shao]{gao2025flip}
Chongkai Gao, Haozhuo Zhang, Zhixuan Xu, Cai Zhehao, and Lin Shao.
\newblock {FLIP}: Flow-centric generative planning as general-purpose
  manipulation world model.
\newblock In \emph{International Conference on Learning Representations}, pages
  21927--21948, 2025{\natexlab{b}}.

\bibitem[Gao et~al.(2026{\natexlab{a}})Gao, Shi, Mu, Lin, Liu, Ng, Cheng, Chen,
  Liu, Li, et~al.]{gao2026maniladder}
Chongkai Gao, Jieao Shi, Zhaoyu Mu, Yudi Lin, Xuanwei Liu, Wei~Ken Ng, Baiye
  Cheng, Anqi Chen, Kerun Liu, Zhuoran Li, et~al.
\newblock {ManiLadder}: Benchmarking robot manipulation through a categorized
  and multi-difficulty level task ladder.
\newblock \emph{arXiv preprint arXiv:2611.16374}, 2026{\natexlab{a}}.

\bibitem[Gao et~al.(2026{\natexlab{b}})Gao, Zhou, Zhu, Zheng, Ge, Li, Wu, Wang,
  Zeng, Shangguan, Wang, Wan, He, Jia, Wu, and He]{gao2026hexashell}
Hongcheng Gao, Alex Zhou, Jay Zhu, Zelin Zheng, Shijia Ge, Xiping Li, Di Wu,
  Yazhe Wang, Jianshu Zeng, Xuan Shangguan, Yongli Wang, Yexing Wan, Lingyu He,
  Zhiqi Jia, Sihang Wu, and Xiao He.
\newblock {HexaShell}: A thin harness for exploring the limits of {VLM} agents
  as robot coding agents.
\newblock arXiv preprint arXiv:2610.23479v1, 2026{\natexlab{b}}.

\bibitem[Ha and Song(2022)]{ha2022flingbot}
Huy Ha and Shuran Song.
\newblock {FlingBot}: The unreasonable effectiveness of dynamic manipulation
  for cloth unfolding.
\newblock In \emph{Proceedings of the Conference on Robot Learning}, pages
  24--33. PMLR, 2022.

\bibitem[Huang et~al.(2026)Huang, Zhang, Chen, Li, Wang, Lyu, Ye, Hong, Wang,
  Su, Xiong, Wu, Xie, Manderson, Ermon, Abbeel, Torralba, Song, Ye, and
  Du]{huang2026rax}
Runhan Huang, Xiangcheng Zhang, Haoyu Chen, Yitong Li, Yen-Jen Wang, Bohan Lyu,
  Haotian Ye, Chuye Hong, Yixuan Wang, Chloe Su, Haoyu Xiong, Yangzhen Wu, Enze
  Xie, Travis Manderson, Stefano Ermon, Pieter Abbeel, Antonio Torralba, Dawn
  Song, Weirui Ye, and Yilun Du.
\newblock Scaling online exploration for robot agents.
\newblock arXiv preprint arXiv:2610.22496, 2026.

\bibitem[Jangir et~al.(2020)Jangir, Aleny{\`a}, and
  Torras]{jangir2020dynamiccloth}
Rishabh Jangir, Guillem Aleny{\`a}, and Carme Torras.
\newblock Dynamic cloth manipulation with deep reinforcement learning.
\newblock In \emph{2020 IEEE International Conference on Robotics and
  Automation (ICRA)}, pages 4630--4636, 2020.

\bibitem[Lin et~al.(2022)Lin, Wang, Huang, and Held]{lin2022vcd}
Xingyu Lin, Yufei Wang, Zixuan Huang, and David Held.
\newblock Learning visible connectivity dynamics for cloth smoothing.
\newblock In \emph{Proceedings of the 5th Conference on Robot Learning}, pages
  256--266. PMLR, 2022.

\bibitem[Liu et~al.(2026)Liu, Mao, Hsu, Kaelbling, and
  Lozano-P{\'e}rez]{liu2026rapid}
Yuyao Liu, Jiayuan Mao, David Hsu, Leslie~Pack Kaelbling, and Tom{\'a}s
  Lozano-P{\'e}rez.
\newblock {RAPID}: Robot agentic programming from demonstrations.
\newblock \emph{arXiv preprint arXiv:2609.30249}, 2026.

\bibitem[Lu et~al.(2026)Lu, Wu, Kou, Fu, Xiao, Mandlekar, Xu, Shi, Goldberg,
  Chen, et~al.]{lu2026aspire}
Runyu Lu, Yubo Wu, Ethan Kou, Letian Fu, Wenli Xiao, Ajay Mandlekar, Yinzhen
  Xu, Guanya Shi, Ken Goldberg, Ang Chen, et~al.
\newblock {ASPIRE}: Agentic {/Skills} discovery for robotics.
\newblock \emph{arXiv preprint arXiv:2607.00272v1}, 2026.

\bibitem[{MMLab \& PhysicalRSI contributors}(2026)]{physicalrsi2026}
{MMLab \& PhysicalRSI contributors}.
\newblock {Physical RSI 1.0}: Recursive self-harness for scaling embodied
  skills.
\newblock \url{https://mmlab.hk/research/PhysicalRSI}, 2026.
\newblock Preview release.

\bibitem[Montesano et~al.(2008)Montesano, Lopes, Bernardino, and
  Santos-Victor]{montesano2008learning}
Luis Montesano, Manuel Lopes, Alexandre Bernardino, and Jos{\'e} Santos-Victor.
\newblock Learning object affordances: From sensory--motor coordination to
  imitation.
\newblock \emph{IEEE Transactions on Robotics}, 24\penalty0 (1):\penalty0
  15--26, 2008.

\bibitem[{OpenAI}(2026)]{openai2026gpt6astra}
{OpenAI}.
\newblock {GPT-6 Astra}.
\newblock \url{https://developers.openai.com/api/docs/models/gpt-6-astra},
  2026.
\newblock Accessed: November 16, 2026.

\bibitem[Pathak et~al.(2017)Pathak, Agrawal, Efros, and
  Darrell]{pathak2017curiosity}
Deepak Pathak, Pulkit Agrawal, Alexei~A. Efros, and Trevor Darrell.
\newblock Curiosity-driven exploration by self-supervised prediction.
\newblock In \emph{Proceedings of the International Conference on Machine
  Learning}, pages 2778--2787. PMLR, 2017.

\bibitem[Raval et~al.(2024)Raval, Zhao, Zhang, Nikolaidis, and
  Seita]{raval2024gptfabric}
Vedant Raval, Enyu Zhao, Hejia Zhang, Stefanos Nikolaidis, and Daniel Seita.
\newblock {GPT-Fabric}: Smoothing and folding fabric by leveraging pre-trained
  foundation models.
\newblock arXiv preprint arXiv:2406.09640, 2024.

\bibitem[U{\u g}ur et~al.(2011)U{\u g}ur, Oztop, and {\c S}ahin]{ugur2011goal}
Emre U{\u g}ur, Erhan Oztop, and Erol {\c S}ahin.
\newblock Goal emulation and planning in perceptual space using learned
  affordances.
\newblock \emph{Robotics and Autonomous Systems}, 59\penalty0 (7--8):\penalty0
  580--595, 2011.

\bibitem[Wu et~al.(2023)Wu, Ning, and Dong]{wu2023foresightful}
Ruihai Wu, Chuanruo Ning, and Hao Dong.
\newblock Learning foresightful dense visual affordance for deformable object
  manipulation.
\newblock In \emph{Proceedings of the IEEE/CVF International Conference on
  Computer Vision}, pages 10947--10956, 2023.

\bibitem[Wu et~al.(2024)Wu, Lu, Wang, Wang, and Dong]{wu2024unigarmentmanip}
Ruihai Wu, Haoran Lu, Yiyan Wang, Yubo Wang, and Hao Dong.
\newblock {UniGarmentManip}: A unified framework for category-level garment
  manipulation via dense visual correspondence.
\newblock In \emph{Proceedings of the IEEE/CVF Conference on Computer Vision
  and Pattern Recognition}, pages 16340--16350, 2024.

\bibitem[Xue et~al.(2023)Xue, Li, Xu, Li, Zheng, and Lu]{xue2023unifolding}
Han Xue, Yutong Li, Wenqiang Xu, Huanyu Li, Dongzhe Zheng, and Cewu Lu.
\newblock {UniFolding}: Towards sample-efficient, scalable, and generalizable
  robotic garment folding.
\newblock In \emph{Proceedings of the Conference on Robot Learning}, pages
  3321--3341. PMLR, 2023.

\bibitem[Zha et~al.(2024)Zha, Cui, Lin, Kwon, Arenas, Zeng, Xia, and
  Sadigh]{zha2024droc}
Lihan Zha, Yuchen Cui, Li-Heng Lin, Minae Kwon, Montserrat~Gonzalez Arenas,
  Andy Zeng, Fei Xia, and Dorsa Sadigh.
\newblock Distilling and retrieving generalizable knowledge for robot
  manipulation via language corrections.
\newblock In \emph{Proceedings of the IEEE International Conference on Robotics
  and Automation}, 2024.

\end{thebibliography}
}
\clearpage
\onecolumn
\appendix
\setcounter{figure}{0}
\setcounter{table}{0}
\setcounter{equation}{0}
\renewcommand{\thefigure}{S\arabic{figure}}
\renewcommand{\thetable}{S\arabic{table}}
\renewcommand{\theequation}{S\arabic{equation}}
\renewcommand{\theHfigure}{supp.\arabic{figure}}
\renewcommand{\theHtable}{supp.\arabic{table}}
\renewcommand{\theHequation}{supp.\arabic{equation}}
\section*{Appendix}
\phantomsection
\addcontentsline{toc}{section}{Appendix}
\graphicspath{{supp_skill_discovery/figs/}}
\section{Additional Implementation and Resource Details}
\label{app:implementation}
The robot platform, the observation and action interface, the success criterion, and the deployment procedure are described in Secs.~\ref{sec:method:setup}, \ref{sec:method:skill_deployment}, and~\ref{sec:exp:setup}. This section adds details that are not covered there.

\subsection{Complete Procedure}
\label{app:algorithm}
Algorithm~\ref{alg:skillgem} lists the complete procedure of \name, from exploration to deployment. The numbers in the comments refer to the blocks of Fig.~\ref{fig:overview}. Blocks 2 and 3 do not depend on each other; the algorithm lists them in the order of the coding-agent prompt (Appendix~\ref{app:prompts}). It uses the notation of Sec.~\ref{sec:method} and five additional symbols: $\pi$ is the base agent, $a_t^{(j)}$ is its $j$-th ranked candidate action at step $t$, $\Phi_t$ is the set of effects observed in record $e_t$, $\mathcal{U}$ is the set of surprises, and $\mathcal{U}^{+}\subseteq\mathcal{U}$ is the set of surprises that are kept, each stored with the failure $f$ it resolves.

\begin{algorithm}[H]
\caption{\name: skill discovery and deployment}
\label{alg:skillgem}
\ifcsname lx@add@creator\endcsname
  \newcounter{skillstep}
  \newcounter{skilldepth}
  \raggedright
  \def\Statex{\newline}
  \def\Require{\textbf{Require:} }
  \def\Ensure{\Statex\textbf{Ensure:} }
  \def\State{\Statex\stepcounter{skillstep}\theskillstep:\quad
    \ifcase\value{skilldepth}\or\quad\or\qquad\fi}
  \def\For#1{\State\textbf{for} #1 \textbf{do}\stepcounter{skilldepth}}
  \def\EndFor{\addtocounter{skilldepth}{-1}\State\textbf{end for}}
  \def\If#1{\State\textbf{if} #1 \textbf{then}\stepcounter{skilldepth}}
  \def\Else{\addtocounter{skilldepth}{-1}\State\textbf{else}\stepcounter{skilldepth}}
  \def\EndIf{\addtocounter{skilldepth}{-1}\State\textbf{end if}}
  \def\Comment#1{\quad$\triangleright$ #1}
\else
  \footnotesize
  \begin{algorithmic}[1]
\fi
\Require base agent $\pi$, coding agent, goal image $g$, one training garment
\Ensure skill library $\mathcal{S}$
\Statex \textbf{Phase 1: Autonomous exploration} \Comment{block 1, Sec.~\ref{sec:exploration_failure}}
\Statex \emph{Output:} interaction records $\mathcal{D}$, the only input to Phase 2
\State $\mathcal{D}\gets\emptyset$
\For{each exploration episode}
    \State reset the garment and capture the observation $o_1$
    \For{$t=1,2,\dots$ until the garment is unfolded or the step limit is reached}
        \State $\pi$ proposes and ranks candidates $\{(a_t^{(j)},i_t^{(j)},w_j)\}_{j=1}^{K_t}$ from $(o_t,g)$
        \State sample the rank $J_t$ with $P(J_t=j)=w_j/\sum_k w_k$ \Comment{rank-biased sampling, Eq.~\ref{eq:rank_sampling}}
        \State execute $a_t=a_t^{(J_t)}$ and capture the observation $o_{t+1}$
        \State $\mathcal{D}\gets\mathcal{D}\cup\{(o_t,i_t,a_t,o_{t+1})\}$ \Comment{interaction record, Eq.~\ref{eq:interaction_record}}
    \EndFor
\EndFor
\Statex \textbf{Phase 2: Offline skill discovery by the coding agent} \Comment{Secs.~\ref{sec:method:action_effect_mining} and~\ref{sec:method:skill_deployment}}
\Statex \emph{Input:} $\mathcal{D}$ from Phase 1. \emph{Output:} skill library $\mathcal{S}$, the only input that Phase 3 adds to the base agent
\State $\mathcal{U}\gets\emptyset$ \Comment{surprises}
\For{each record $e_t=(o_t,i_t,a_t,o_{t+1})\in\mathcal{D}$} \Comment{block 3}
    \State $\Phi_t\gets$ physical effects observed between $o_t$ and $o_{t+1}$, each written as $(r,p,\delta)$ \Comment{Eq.~\ref{eq:semantic_effect}}
    \State $\mathcal{U}\gets\mathcal{U}\cup\{(e_t,\phi):\phi\in\Phi_t,\ \phi\text{ not anticipated in }i_t\}$
\EndFor
\State $\mathcal{F}\gets$ states in $\mathcal{D}$ in which the robot is repeatedly stuck, grouped by configuration \Comment{block 2, failure library}
\State $\mathcal{U}^{+}\gets\emptyset$ \Comment{kept surprises}
\For{each surprise $u=(e_t,\phi)\in\mathcal{U}$} \Comment{block 4, verify and filter}
    \If{$\phi$ could resolve some failure $f\in\mathcal{F}$}
        \State $\mathcal{U}^{+}\gets\mathcal{U}^{+}\cup\{(u,f)\}$ \Comment{useful surprise: keep}
    \Else
        \State discard $u$ \Comment{random surprise}
    \EndIf
\EndFor
\State group the elements of $\mathcal{U}^{+}$ that address similar failures \Comment{block 5, skill consolidation}
\State for each group, write a skill $s_k=(c_k,\sigma_k,\phi_k,\mathcal{E}_k)$ as a \texttt{SKILL.md} file \Comment{Eq.~\ref{eq:skill_record}}
\State $\mathcal{S}\gets\{s_k\}_{k=1}^{M}$
\Statex \textbf{Phase 3: Deployment on a new garment} \Comment{Sec.~\ref{sec:method:skill_deployment}}
\Statex \emph{Input:} $\mathcal{S}$ from Phase 2; $\mathcal{D}$ and $\mathcal{F}$ are no longer used
\For{$t=1,2,\dots$ until the garment is unfolded or the step limit is reached}
    \State $\pi$ reads $(o_t,g,\mathcal{S})$
    \If{the applicability condition $c_k$ of some skill holds in $o_t$}
        \State $\pi$ instantiates the strategy $\sigma_k$ on $o_t$ to obtain $a_t$
    \Else
        \State $\pi$ chooses $a_t$ by its own judgment
    \EndIf
    \State execute $a_t$ and capture the observation $o_{t+1}$
\EndFor
\ifcsname lx@add@creator\endcsname
  \par
\else
  \end{algorithmic}
\fi
\end{algorithm}

\subsection{Implementation Details}
\paragraph{Agent Configuration.}
Both the base agent and the offline coding agent use GPT-6 Astra with high reasoning effort.

\paragraph{Skill Storage.}
Discovered skills are stored as \texttt{SKILL.md} files and incorporated into the agent's existing skill environment.

\paragraph{Inference Latency and Token Usage.}
During deployment, SkillGEM requires only one base-agent decision per manipulation step, without an additional skill-selection model. We conducted a preliminary latency measurement using two repeated requests with identical inputs. The two requests took $22.15$ and approximately $28.0$ seconds (mean $25.1$ seconds). Each request used 4,166 input tokens and generated an average of 612.5 output tokens. These measurements reflect model request latency rather than physical robot execution time.

\section{Prompts}
\label{app:prompts}
This section gives the prompts of the two agents in SkillGEM: the base agent, which acts on the robot during exploration and deployment, and the coding agent, which analyzes the recorded interactions offline and writes the skills. For clarity and readability, we present simplified versions of the prompts to highlight the key ideas behind our approach. More detailed versions are available in our \href{https://github.com/WhiteEurya/SkillGEM/tree/main/prompts}{GitHub repository}.

\subsection{Base-Agent Prompt}
At each step the base agent receives the current RGB observation $o_t$, the goal image $g$ and the skill library, and returns $K_t$ ranked candidate actions (Sec.~\ref{sec:exploration_failure}); the prompt below asks for three candidates, as illustrated in Fig.~\ref{fig:exploration}. Each candidate is a \texttt{lift\_pull\_place} command (Eq.~\ref{eq:action}), with the grasp point, the target point and the lifting height, together with its pre-execution intention $i^{(j)}_t$, the expected physical effect. During exploration the skill library is empty and a candidate is selected by rank-biased sampling (Eq.~\ref{eq:rank_sampling}); the selected action, its intention and the observations before and after execution form the interaction record $e_t$ (Eq.~\ref{eq:interaction_record}). During deployment the library contains the acquired skills, and the agent checks the applicability conditions of each skill against the current observation and instantiates the strategy of a matching skill (Sec.~\ref{sec:method:skill_deployment}). All candidates are produced in one agent call, so each manipulation step involves a single agent decision. The prompt is the same in both phases and for the zero-shot base agent; only the content of \texttt{skills/} differs.
\begin{promptbox}
\begin{Verbatim}[breaklines,breakanywhere,fontsize=\footnotesize]
You control a robot that unfolds a garment lying on a table. Each action is one lift-pull-place executed by one arm: the gripper grasps the cloth at a grasp point, lifts it, pulls it to a place point and releases it.

Inputs in the current directory:
- observation.png: the current RGB observation of the garment.
- goal.png: the goal state, a coarsely unfolded garment with both sleeves extended outward and no substantial folds or self-occlusion. Minor wrinkles and positional offsets are acceptable.
- skills/: the skill library. Each skills/<name>/SKILL.md says when to use the skill, how to act (as constructions on the image), and when to stop. The library may be empty.

Pixel coordinates are (x, y) in observation.png, with the origin at the top-left corner, x to the right and y downwards. Grasp points must lie on the cloth. Place points must stay on the table, inside the image.

Task. Look at observation.png and goal.png, and read every SKILL.md in skills/. Decide whether the current state matches the "When to use" conditions of a skill. If one matches, apply its "How to act" to this image: build the construction it describes from what you see and turn it into a grasp point and a place point. If none matches, or the library is empty, act on your own judgement. Propose three candidate actions, ranked from the one you expect to help most. For each, state the intention before acting: the effect you expect, written so that it can be checked against the next image, and name the skill it follows, or "none".

Output only a JSON object in this format:
{"state": "what you see: which parts are visible, which are folded or hidden, where",
 "candidates": [
   {"rank": 1, "grasp_px": [x, y], "place_px": [x, y], "lift_height": "low | medium | high",
    "skill": "skill name or none",
    "intention": "the effect you expect this action to have on the garment"},
   ... (3 candidates, best first)
 ],
 "done": false}
Set "done" to true and give no candidates if the garment already matches the goal.
\end{Verbatim}
\end{promptbox}

\subsection{Coding-Agent Prompts for Skill Discovery}
The coding agent receives the interaction records together with the before/after observations and carries out failure collection (Sec.~\ref{sec:exploration_failure}), action--effect mining (Sec.~\ref{sec:method:action_effect_mining}) and skill extraction (Sec.~\ref{sec:method:skill_deployment}). Observed effects are recorded as $\phi=(r,p,\delta)$ (Eq.~\ref{eq:semantic_effect}), which the prompts write as (region, observable property, change). The steps are listed in the order given to the coding agent: the failure library built in Step~2 is the library $\mathcal{F}$ of Sec.~\ref{sec:exploration_failure}, and Step~3 applies it to select effects as described in Sec.~\ref{sec:method:action_effect_mining}. For the ablation in Sec.~\ref{sec:ablation}, the prompt is changed only in the ablated component, as summarized in Table~\ref{tab:variants}; consolidation and abstraction are identical in all variants.
\begin{table}[H]\centering\small
\caption{\textbf{Differences between the skill-discovery variants.}}\label{tab:variants}
\resizebox{\linewidth}{!}{\begin{tabular}{@{}lccccc@{}}
\toprule
Variant & intention in records & A/E comparison & failure library & effect selection & consolidation + abstraction\\
\midrule
No Discovery & -- & -- & -- & -- & no library\\
Full SkillGEM & yes & yes & yes & failure-guided & same\\
w/o A/E & no & no (outcomes only) & yes & strategies from failures & same\\
w/o Failure & yes & yes & no & reproducible effects & same\\
\bottomrule
\end{tabular}}
\end{table}
\subsubsection*{Full SkillGEM}
\begin{promptbox}
\begin{Verbatim}[breaklines,breakanywhere,fontsize=\footnotesize]
You are given the interaction history of a robot unfolding a garment. Each interaction is one lift-pull-place action and is shown as a pair of observations, BEFORE and AFTER. Interactions are numbered in time order and grouped into episodes; within an episode the AFTER of one interaction is usually the BEFORE of the next.

For every interaction you also receive the executed action (grasped part and drag direction) and the intention the agent recorded before executing it, i.e. the effect it expected.

Goal state: the garment is coarsely unfolded, both sleeves extend outward, and the body has no substantial folds or self-occlusion; minor wrinkles and positional offsets are acceptable.

Task: discover skills that help the robot unfold the garment. Follow the steps below.

Step 1 (intention-outcome comparison). For every interaction, compare the recorded intention with what actually happened. List every change in the whole garment as (region, observable property, change), e.g. (left sleeve, exposure, increased), (far half of the body, fold, opened). Mark the changes that the intention did not anticipate, paying particular attention to regions other than the grasped one. Do this for successful and unsuccessful interactions alike, and note whether the garment state improved.

Step 2 (failure library). Identify the configurations in which the robot repeatedly gets stuck: the same configuration persists for several steps without progress, or recurs across episodes while the actions used there keep failing. Group identical configurations into one class and describe, for each class, what it looks like, what the robot kept doing, and why that did not help.

Step 3 (failure-guided effect selection). For every unanticipated change from step 1, ask whether producing this effect on purpose could resolve one of the classes in the failure library. Keep the effects that can, together with the action that produced them and the class they resolve; discard effects with no such use, such as a mere rotation or shift of the garment.

Step 4 (consolidation). Merge candidates that address the same difficulty and rest on the same manipulation principle into one skill, keeping the conditions under which each holds. Prefer fewer skills, each tied to a concrete garment configuration, over many generic ones.

Step 5 (abstraction). Rewrite each skill in terms of garment structures that can be identified in any observation, such as the outline, fold edges, free edges and the spatial relations between garment regions, so that it applies to any part of the garment and to garments of other sizes and materials. Specify where to grasp and in which direction to pull relative to these structures, use the contrast between successful and unsuccessful actions in the same configuration, and explain the outcome by how the cloth layers move against the table and against each other. Merge skills that share the same procedure.

Output each skill as a SKILL.md with a short description and the sections When to use, How to act, When to stop, and Evidence. The skills are read by the base agent, which sees only the current observation and the goal image, so describe everything through structures visible in the observation, without coordinates and without features specific to this garment.
\end{Verbatim}
\end{promptbox}

\subsubsection*{w/o A/E}
\begin{promptbox}
\begin{Verbatim}[breaklines,breakanywhere,fontsize=\footnotesize]
You are given the interaction history of a robot unfolding a garment. Each interaction is one lift-pull-place action and is shown as a pair of observations, BEFORE and AFTER. Interactions are numbered in time order and grouped into episodes; within an episode the AFTER of one interaction is usually the BEFORE of the next.

For every interaction you also receive the executed action (grasped part and drag direction).

Goal state: the garment is coarsely unfolded, both sleeves extend outward, and the body has no substantial folds or self-occlusion; minor wrinkles and positional offsets are acceptable.

Task: discover skills that help the robot unfold the garment. Follow the steps below.

Step 1 (outcomes). For every interaction, record what the action did and list every change in the whole garment as (region, observable property, change), e.g. (left sleeve, exposure, increased), (far half of the body, fold, opened). Note whether the garment state improved.

Step 2 (failure library). Identify the configurations in which the robot repeatedly gets stuck: the same configuration persists for several steps without progress, or recurs across episodes while the actions used there keep failing. Group identical configurations into one class and describe, for each class, what it looks like, what the robot kept doing, and why that did not help.

Step 3 (failure-guided strategy extraction). For every class in the failure library, find the actions, in that configuration or in similar ones, whose outcome made progress on it. Keep them as candidate strategies, together with the class they resolve.

Step 4 (consolidation). Merge candidates that address the same difficulty and rest on the same manipulation principle into one skill, keeping the conditions under which each holds. Prefer fewer skills, each tied to a concrete garment configuration, over many generic ones.

Step 5 (abstraction). Rewrite each skill in terms of garment structures that can be identified in any observation, such as the outline, fold edges, free edges and the spatial relations between garment regions, so that it applies to any part of the garment and to garments of other sizes and materials. Specify where to grasp and in which direction to pull relative to these structures, use the contrast between successful and unsuccessful actions in the same configuration, and explain the outcome by how the cloth layers move against the table and against each other. Merge skills that share the same procedure.

Output each skill as a SKILL.md with a short description and the sections When to use, How to act, When to stop, and Evidence. The skills are read by the base agent, which sees only the current observation and the goal image, so describe everything through structures visible in the observation, without coordinates and without features specific to this garment.
\end{Verbatim}
\end{promptbox}

\subsubsection*{w/o Failure}
\begin{promptbox}
\begin{Verbatim}[breaklines,breakanywhere,fontsize=\footnotesize]
You are given the interaction history of a robot unfolding a garment. Each interaction is one lift-pull-place action and is shown as a pair of observations, BEFORE and AFTER. Interactions are numbered in time order and grouped into episodes; within an episode the AFTER of one interaction is usually the BEFORE of the next.

For every interaction you also receive the executed action (grasped part and drag direction) and the intention the agent recorded before executing it, i.e. the effect it expected.

Goal state: the garment is coarsely unfolded, both sleeves extend outward, and the body has no substantial folds or self-occlusion; minor wrinkles and positional offsets are acceptable.

Task: discover skills that help the robot unfold the garment. Follow the steps below.

Step 1 (intention-outcome comparison). For every interaction, compare the recorded intention with what actually happened. List every change in the whole garment as (region, observable property, change), e.g. (left sleeve, exposure, increased), (far half of the body, fold, opened). Mark the changes that the intention did not anticipate, paying particular attention to regions other than the grasped one. Do this for successful and unsuccessful interactions alike, and note whether the garment state improved.

Step 2 (effect collection). Take every unanticipated change from step 1 and keep, as a candidate, every effect that occurs in more than one interaction, together with the action that produced it.

Step 3 (consolidation). Merge candidates that address the same difficulty and rest on the same manipulation principle into one skill, keeping the conditions under which each holds. Prefer fewer skills, each tied to a concrete garment configuration, over many generic ones.

Step 4 (abstraction). Rewrite each skill in terms of garment structures that can be identified in any observation, such as the outline, fold edges, free edges and the spatial relations between garment regions, so that it applies to any part of the garment and to garments of other sizes and materials. Specify where to grasp and in which direction to pull relative to these structures, use the contrast between successful and unsuccessful actions in the same configuration, and explain the outcome by how the cloth layers move against the table and against each other. Merge skills that share the same procedure.

Output each skill as a SKILL.md with a short description and the sections When to use, How to act, When to stop, and Evidence. The skills are read by the base agent, which sees only the current observation and the goal image, so describe everything through structures visible in the observation, without coordinates and without features specific to this garment.
\end{Verbatim}
\end{promptbox}

\section{Skills Discovered by SkillGEM}
\label{app:skills}
Each skill is stored as a \texttt{SKILL.md} file and represented as $s_k=(c_k,\sigma_k,\phi_k,\mathcal{E}_k)$ (Eq.~\ref{eq:skill_record}): the applicability conditions $c_k$ (\emph{When to use}), the manipulation strategy $\sigma_k$ (\emph{How to act}), the target physical effect $\phi_k$ (\emph{Target effect}), and the supporting evidence $\mathcal{E}_k$ (\emph{Evidence}). Besides the sections requested by the prompt, each skill states its target effect, and some add a short physical explanation (\emph{Why it works}), following Step~5 of the prompt; the stopping condition (\emph{When to stop}) is part of the strategy $\sigma_k$. Grasp points and drag directions are written in terms of observable garment structures, such as fold lines, free edges and the outline, rather than coordinates. The library discovered on the source garment G0 contains the four skills illustrated in Fig.~\ref{fig:skill_examples}: opposite-side unfolding (Sec.~\ref{skill:opposite}), make space (Sec.~\ref{skill:space}), folded-flap unfolding (Sec.~\ref{skill:flap}) and sleeve extension (Sec.~\ref{skill:sleeve}). They address concealed garment regions, workspace constraints, folded fabric layers and retracted sleeves, respectively.

\subsection{Opposite-side unfolding}\label{skill:opposite}
\allowboxbreak
\begin{skillbox}
\texttt{slide\_top\_layer\_off\_fold}\quad Use when the garment has a fold edge but the folded cloth is pressed underneath or caught between layers, so that no free end of a flap can be grasped. Grasp a single layer on the opposite side, away from the fold edge, and pull it away along the normal of the fold edge, so that the top layer slides off the layer pressed underneath.

\paragraph{Target effect}
The hidden part comes out from under the body: the straight stretch of the outline disappears and the missing sleeve or half of the body reappears, a crease across the body opens and the body regains its length, or a twisted narrow tube widens to the width of its root.

\paragraph{When to use}
\begin{itemize}[leftmargin=1.6em,itemsep=1pt,topsep=2pt]
\item There is a fold edge $C$ and no free edge of a flap that could be grasped and flipped back (otherwise use folded-flap unfolding).
\item \textit{Outer fold.} A conspicuously straight stretch $C$ of the outline, with sharp corners at both ends, where a sleeve or half of the body should extend beyond $C$; the garment is narrower along the normal of $C$ than on the opposite side. A sleeve tucked under the body (a short straight edge at the shoulder with no sleeve) belongs here.
\item \textit{Crease.} A fold edge $C$ crosses the body from one side of the outline to the other, with body cloth on both sides; the garment is clearly shorter than the goal along the normal of $C$.
\item \textit{Tube.} A part of the garment, usually the lower body, is twisted into a narrow strip whose width is much smaller than the body at its root.
\end{itemize}
\paragraph{How to act}
\begin{itemize}[leftmargin=1.6em,itemsep=1pt,topsep=2pt,beginpenalty=10000]
\item[1.] \textbf{Chord.} Take the two end points $A$, $B$ of the fold edge $C$ and draw the chord $L=AB$ with midpoint $M$. Use the chord even when $C$ is curved or jagged. For a tube, take one of its long edges as $C$.
\item[2.] \textbf{Normal $n$.} Point $n$ toward the layer that will be moved: into the garment for an outer fold, toward the region bounded by $C$ for a crease, and toward the body at the root for a tube.
\item[3.] \textbf{Hidden width $w$.} Mirror the opposite outline across the body axis (collar midpoint to hem midpoint); $w$ is how far the mirrored outline extends beyond $L$. For a crease, use half the missing length; for a tube, the root width minus the tube width.
\item[4.] \textbf{Grasp point $G$.} Cast a ray from $M$ along $n$ and let $Q$ be its intersection with the outline on the opposite side. Take $G$ on a single layer of $MQ$ close to $Q$, typically at two thirds to four fifths of $MQ$, farther than $1.2w$ from $L$ and at least a quarter chord length away from $A$ and $B$.
\item[5.] \textbf{Drag.} Drag $G$ along $n$, away from $L$, by about $2w$, keeping the drag line through $M$ and at least $70^\circ$ to $L$. Limit a single drag to about a third of the garment width.
\end{itemize}
\textit{Why it works.} The layer pressed underneath lies directly on the table with the top layer on it, so its friction with the table exceeds the friction between the layers. When only the top layer is grasped and pulled away from the fold edge along its normal, it slides over the lower layer while the lower layer stays in place; the fold edge rolls in the pulling direction at about half the gripper speed, and the hidden part emerges. Releasing a hidden width $w$ takes a drag of about $2w$. Grasping at an end point of the fold or inside the double layer pinches both layers and translates the garment; dragging parallel to the fold only rotates it.

\paragraph{When to stop}
\begin{itemize}[leftmargin=1.6em,itemsep=1pt,topsep=2pt]
\item Stop when the straight stretch of the outline or the crease is gone and the hidden part is visible.
\item If the observation shows a flap with a visible free edge on top, use folded-flap unfolding instead.
\end{itemize}
\paragraph{Evidence}
Pulling the body on the opposite side brought out half-bodies and sleeves folded underneath at the far side, an effect not anticipated in the recorded intentions; in the same large outer-fold states, grasping fold end points such as hem corners or sleeve tips and pulling along the fold stayed ineffective over many steps. Pulling one side perpendicular to a crease opened it, while pulls parallel to the crease or small tugs near it did not.
\end{skillbox}

\subsection{Make space}\label{skill:space}
\allowboxbreak
\begin{skillbox}
\texttt{move\_back\_to\_center}\quad Use when one side of the garment touches or crosses the edge of the table or the image, and the part to be unfolded, a sleeve or the hem, lies on that side. Drag the whole garment back toward the centre before unfolding.

\paragraph{Target effect}
The whole garment lies inside the workspace with free space on every side, at least one sleeve length, so that the next unfolding pull has room.

\paragraph{When to use}
\begin{itemize}[leftmargin=1.6em,itemsep=1pt,topsep=2pt]
\item One side of the garment touches or crosses the table edge or the image border.
\item The part that still has to be unfolded, a sleeve or the hem, lies on that side, so pulling it outward would push it off the workspace.
\end{itemize}
\paragraph{How to act}
\begin{itemize}[leftmargin=1.6em,itemsep=1pt,topsep=2pt]
\item[1.] Do not unfold yet. Grasp the shoulder or the hem on the side away from the table edge.
\item[2.] Drag the whole garment straight toward the centre of the table until there is free space of at least one sleeve length on every side. Grasp along a broad edge, such as the shoulder line or the hem, so that a single-point drag does not fold the other half over.
\item[3.] Once the garment is back in the centre, perform the unfolding action that was originally intended.
\end{itemize}
\paragraph{When to stop}
\begin{itemize}[leftmargin=1.6em,itemsep=1pt,topsep=2pt]
\item Stop when the garment is entirely inside the image with free space to every edge.
\item Never keep pulling toward the table edge: on that side there is no room to unfold, and the cloth only piles up.
\end{itemize}
\paragraph{Evidence}
Unfolding pulls on a part lying at the table edge piled the cloth up instead of spreading it, and garments that drifted to the edge during repeated pulls on one side stopped improving.
\end{skillbox}

\clearpage
\subsection{Folded-flap unfolding}\label{skill:flap}
\allowboxbreak
\begin{skillbox}
\linespread{0.95}\selectfont
\texttt{reflect\_flap\_across\_fold}\quad Use when a piece of the garment (a sleeve, a shoulder flap, a hem corner, or a whole half) is folded over and lies on top of the rest, so that there is a visible crease line inside the outline with stacked cloth on one side and the outline is cut off straight where that piece should stick out. Grasp the flap's free edge and mirror it back across the fold line.

\paragraph{Target effect}
The stacked region next to L is gone, the outline now sticks out past L where the flap was (the sleeve points away from the shoulder, the corner is restored), and no crease remains along L.
\paragraph{When to use}
\begin{itemize}[leftmargin=1.6em,itemsep=1pt,topsep=2pt]
\item Inside the garment outline you can see a fold edge (a crease line). On one side of it, a flap of cloth lies on top of the layer below. The flap has its own free edge that ends inside the outline.
\item At the same place, the outline is missing a protrusion it should have compared with the goal shape: a sleeve does not stick out from the shoulder, a corner of the body is missing, or the garment is only half as wide as it should be.
\item Typical cases:
\begin{itemize}[leftmargin=1.4em,itemsep=1pt,topsep=2pt]
\item a sleeve folded across the chest (its cuff end lies on the body);
\item a shoulder flap folded down over the neckline area;
\item a hem corner folded up onto the body;
\item the garment folded in half (the top half is the flap).
\end{itemize}
\item Do not use this if no free edge of the flap is visible, i.e. the flap is hidden underneath and the fold edge is the outline itself. Use opposite-side unfolding for that.
\end{itemize}
\paragraph{How to act}
\begin{itemize}[leftmargin=1.6em,itemsep=1pt,topsep=2pt]
\item[1.] \textbf{Fold line L.} Find the two ends of the fold edge, where the crease meets the outline or fades out. Draw the straight line through these two ends. Use this straight chord as L even if the crease itself is curved or jagged.
\item[2.] \textbf{Flap side.} The flap side of L is the side where cloth is stacked, i.e. where the flap lies on top. The open side is the side where the outline is cut off.
\item[3.] \textbf{Distance d.} Along the flap's free edge (the part of the flap's boundary that is not on L), find the point farthest from L, measured perpendicular to L. Call that perpendicular distance d.
\item[4.] \textbf{Grasp point G.} Take that farthest point.
\begin{itemize}[leftmargin=1.4em,itemsep=1pt,topsep=2pt]
\item If it is a thin sharp spike, use the middle of the free edge instead.
\item Move G slightly inward from the edge, by about one tenth of d, so that the gripper pinches only the top flap.
\item G must be at least d/3 away from L. Never grasp on the crease itself.
\end{itemize}
\item[5.] \textbf{Drag direction.} Perpendicular to L, starting on the flap side, crossing L, and ending on the open side. This is also the direction pointing outward from the body.
\item[6.] \textbf{Drag length.} About 2d, so that G ends up near its mirror image across L. Never drag less than d.
\item[7.] \textbf{Long flaps.} If L is longer than about 2d, grasp the free-edge point nearest one end of L and reflect it across L; the part near the other end is reflected in the same way at a later step.
\end{itemize}
\smallskip\textit{Why it works.}
\begin{itemize}[leftmargin=1.6em,itemsep=1pt,topsep=2pt]
\item The lower layer is pressed against the table and held by table friction. Cloth-on-cloth friction between the flap and the lower layer is weaker, so the pinched flap slides over the lower layer.
\item The hinge at L stays where it is until the flap's material has passed over it. The flap then lands on the open side, mirrored.
\item Grasping the crease pinches all layers together, so the hinge moves and the flap travels with it, still on top.
\item Dragging parallel to L only shears or rotates the flap.
\item Dragging less than d only lifts the flap halfway, and it falls back.
\item Grasping a single layer in the interior of the body and dragging it toward the body creates a new flap. Do not do this.
\end{itemize}
\paragraph{When to stop}
\begin{itemize}[leftmargin=1.6em,itemsep=1pt,topsep=2pt]
\item \textbf{A flap still lies partly across L:} grasp the free-edge point farthest from L and reflect it.
\item \textbf{No flap with stacked layers remains:} stop using this skill.
\end{itemize}
\paragraph{Evidence}
Dragging the free end of a sleeve that lies on the chest outward across the shoulder hinge flips the sleeve out in a single step; shoulder flaps and flipped top layers reopen in the same way. Grasping on the hinge, on an unrelated part, or inside a single layer and dragging it over the body leaves the flap in place or creates a new over-fold. The drag length of about $2d$ and the two-pull rule for long flaps follow from the drags that opened the flap completely; a garment folded in half is handled as one long flap.
\end{skillbox}

\subsection{Sleeve extension}\label{skill:sleeve}
\allowboxbreak
\begin{skillbox}
\texttt{extend\_crumpled\_sleeve}\quad Use when the body is basically flat and the other sleeve already points outward, but one sleeve is crumpled into a lump beside the shoulder or twisted into a point. Grasp its cuff and drag it outward along the continuation of the shoulder line.

\paragraph{Target effect}
The cuff lies outside the body outline and the sleeve points away from the collar; a sleeve that is still slightly pointed or wrinkled counts as extended.

\paragraph{When to use}
\begin{itemize}[leftmargin=1.6em,itemsep=1pt,topsep=2pt]
\item The body is basically flat and the other sleeve already points outward.
\item One sleeve is crumpled into a lump beside the shoulder or twisted into a point, and its cuff is visible.
\item If the sleeve is trapped under the body and no cuff is visible, use opposite-side unfolding instead.
\end{itemize}
\paragraph{How to act}
\begin{itemize}[leftmargin=1.6em,itemsep=1pt,topsep=2pt]
\item[1.] Grasp the cuff edge of the sleeve, its free edge farthest from the collar, rather than the sleeve root.
\item[2.] Drag outward along the continuation of the shoulder line, away from the collar, by at most one sleeve length, ending outside the side edge of the body.
\item[3.] The drag must have no component toward the centre line of the body or the chest; pulling the sleeve over the chest or collar creates a new flap.
\end{itemize}
\paragraph{When to stop}
\begin{itemize}[leftmargin=1.6em,itemsep=1pt,topsep=2pt]
\item Stop as soon as the cuff lies outside the body outline.
\item If the garment lies near the table edge, make space first.
\end{itemize}
\paragraph{Evidence}
Grasping the cuff and dragging along the shoulder line brought crumpled sleeves out in one step. Repeated pulls on the sleeve root left a twisted sleeve unchanged while the garment drifted toward the table edge, and pulls toward the chest or collar folded the sleeve over the body.
\end{skillbox}

\section{Image Sequences}
\subsection{Exploration}
Two example exploration episodes on the source garment G0. Each panel is the observation before one lift--pull--place step, in order; the last panel is the final state.

\begin{figure}[H]\centering
\includegraphics[width=\linewidth]{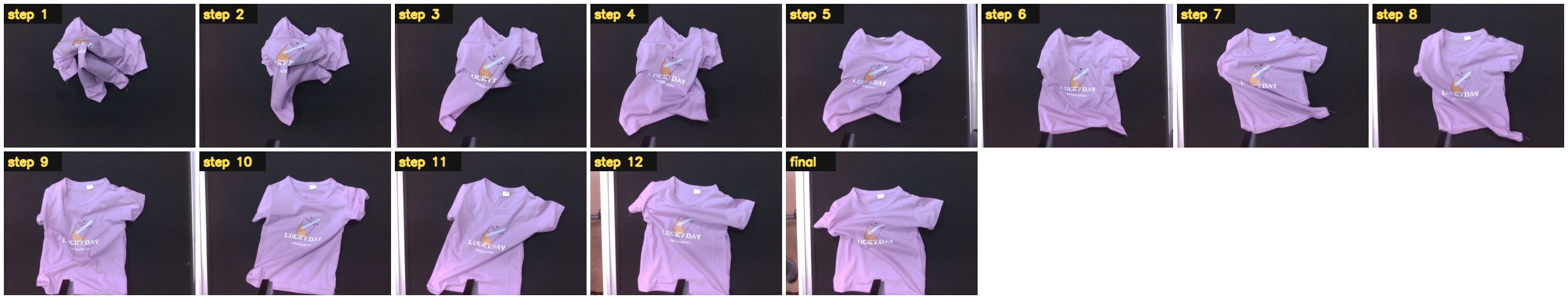}
\caption{An exploration episode with 12 steps.}
\label{fig:supp_explore_long}
\end{figure}
\begin{figure}[H]\centering
\includegraphics[width=\linewidth]{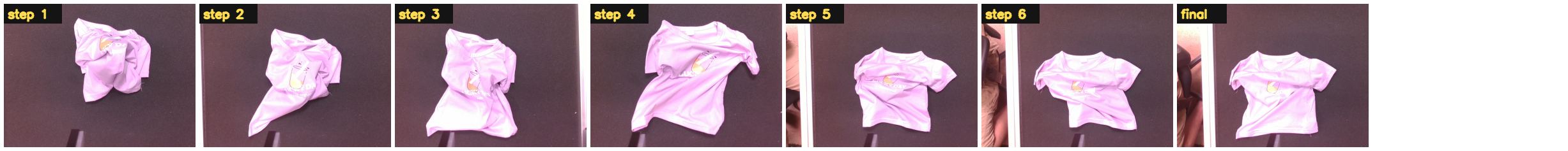}
\caption{An exploration episode with 6 steps.}
\label{fig:supp_explore_short}
\end{figure}

\subsection{Execution with the Acquired Skills}

\begin{figure}[H]\centering
\includegraphics[width=\linewidth]{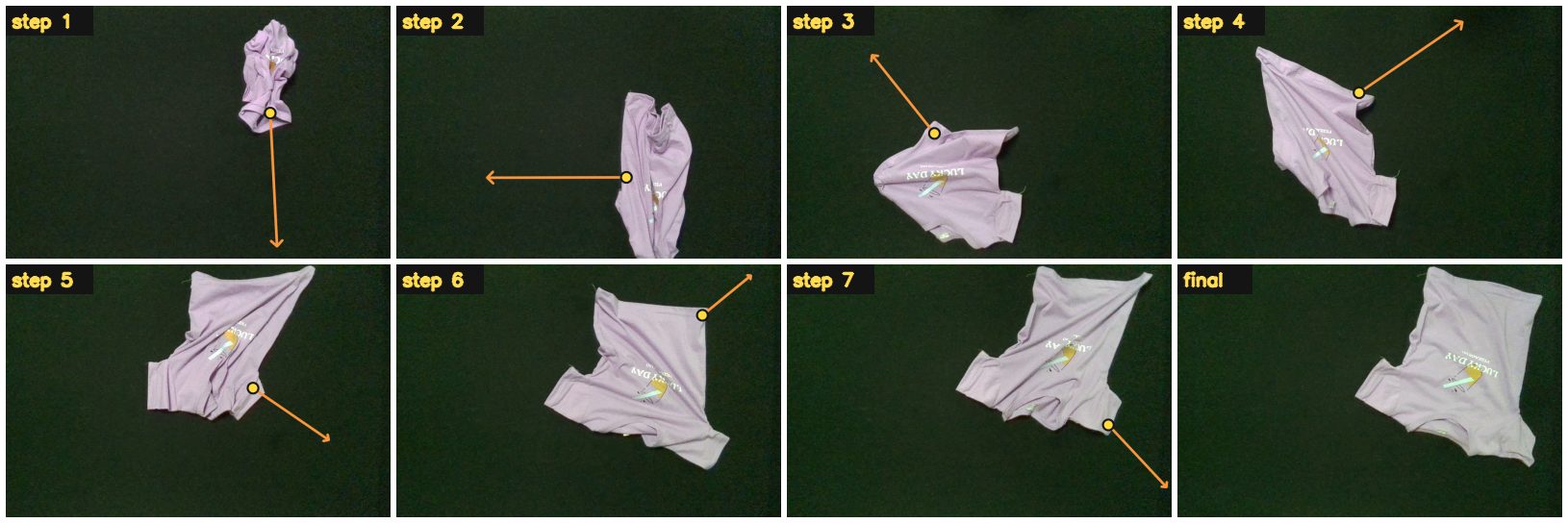}
\caption{Real-robot execution after skill acquisition. Each panel is the observation before a step; the yellow dot is the grasp point and the arrow goes to the place point. The last panel is the final state.}
\label{fig:supp_execution}
\end{figure}

\subsection{Successful Unfolding Sequences}
\begin{figure}[H]\centering
\includegraphics[width=\linewidth]{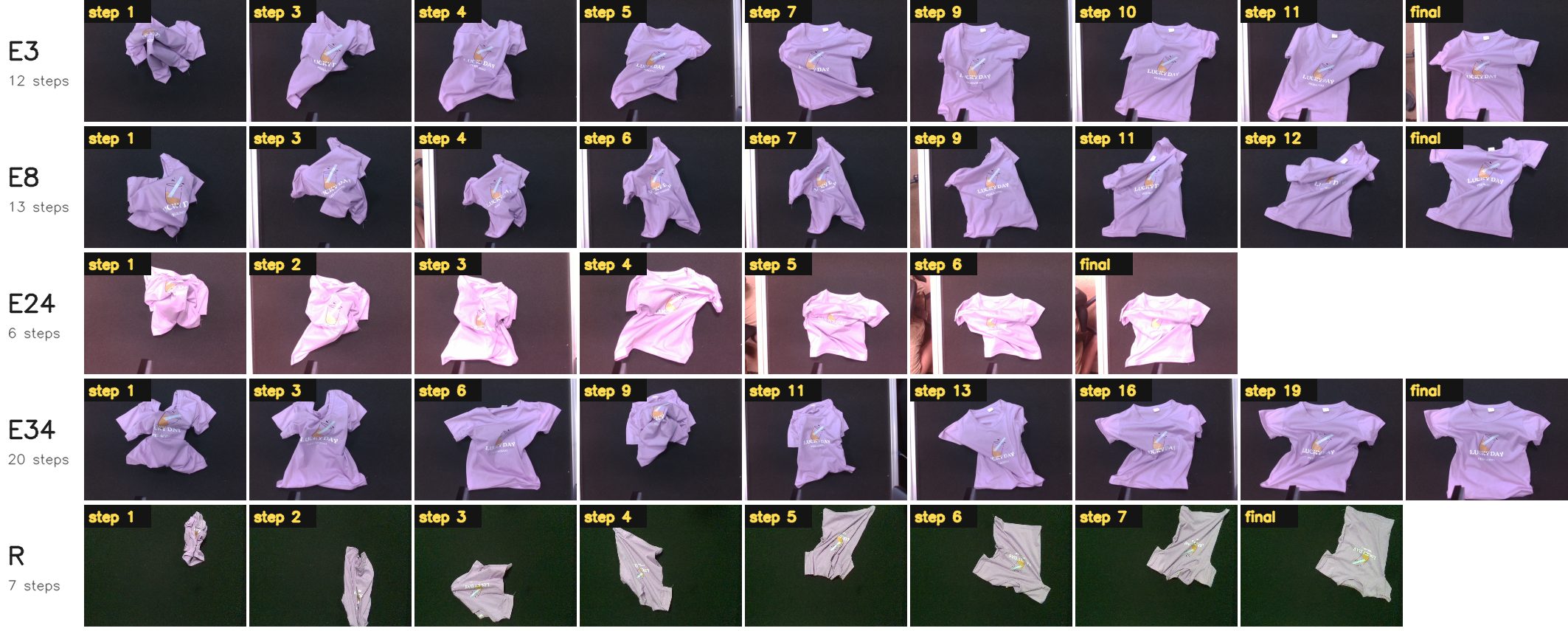}
\caption{Successful unfolding sequences. Each row is one episode whose final state has both sleeves extended and the body spread without large folds; columns are steps from left to right, ending with the final state. Episodes longer than nine frames are shown with evenly spaced steps. Row labels are episode identifiers. The first four rows are exploration episodes; the last row (R) is the execution sequence in Fig.~\ref{fig:supp_execution}.}
\label{fig:supp_success}
\end{figure}


\subsection{Cross-Garment Generalization}
\label{sec:cross_garment_sequences}

We provide one representative real-world unfolding sequence for each of the seven unseen evaluation garments G1--G7.
The acquired skill library remains frozen throughout the cross-garment evaluation.

\newcommand{\garmentsequence}[2]{%
  \begin{figure}[H]
    \centering
    \includegraphics[
      width=\linewidth,
      height=0.82\textheight,
      keepaspectratio
    ]{#1_sequence.pdf}
    \caption{SkillGEM unfolding sequence for #2 (#1).}
    \label{fig:sequence_#1}
  \end{figure}
}

\garmentsequence{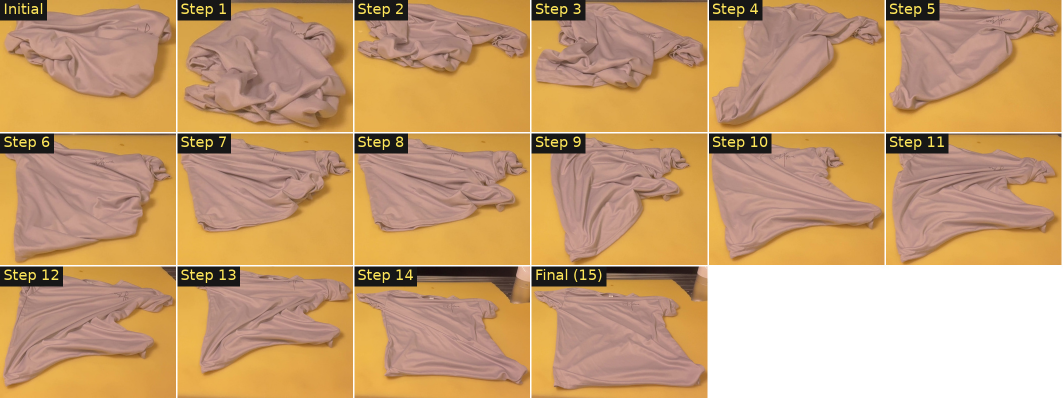}{the unseen large garment}
\garmentsequence{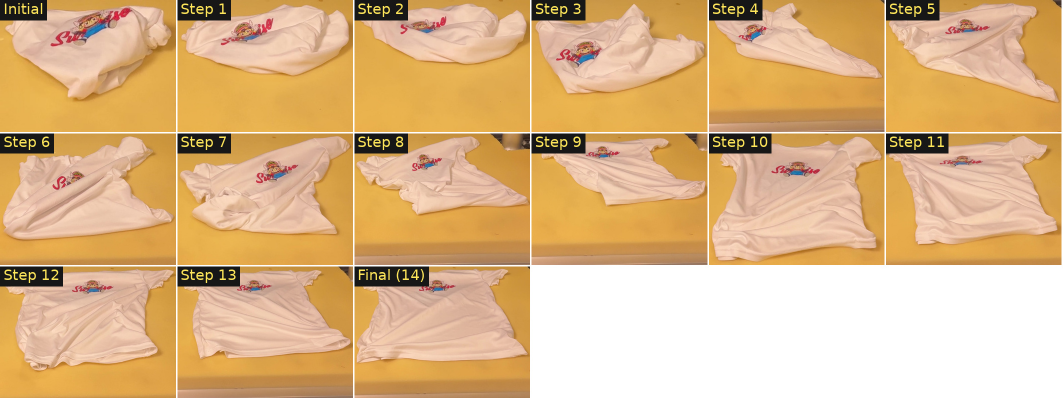}{the unseen large garment}
\garmentsequence{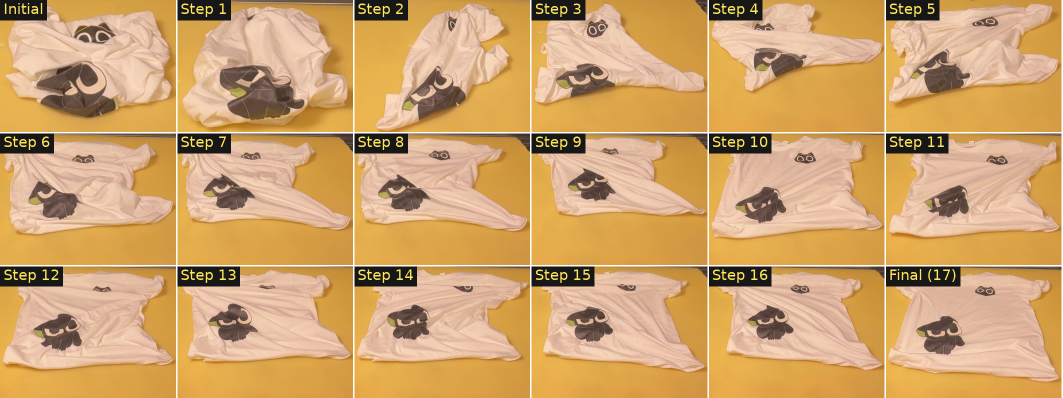}{the unseen medium-sized garment}
\garmentsequence{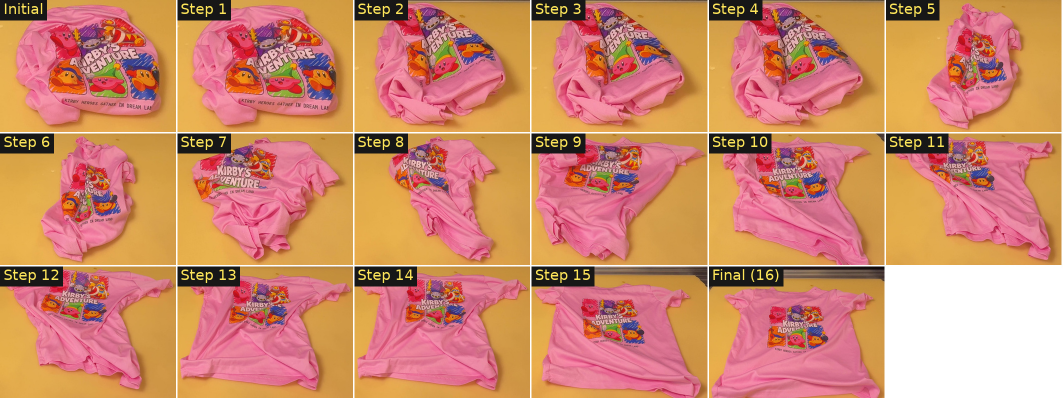}{the unseen large garment}
\garmentsequence{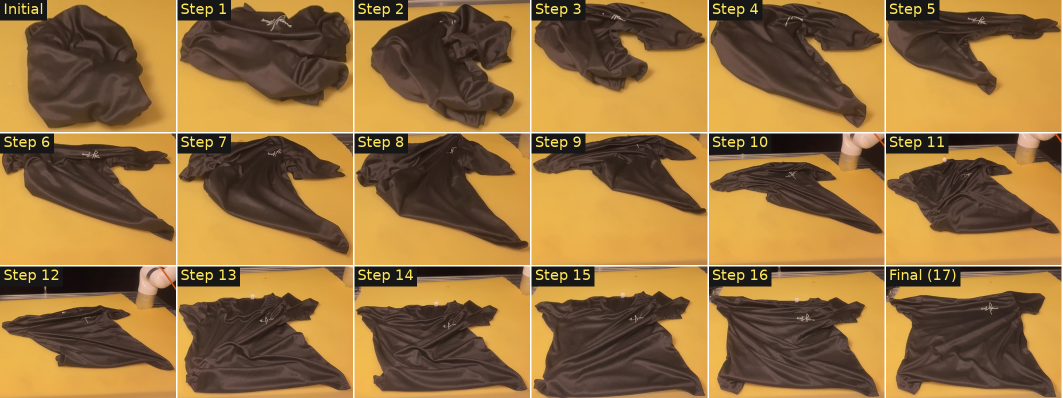}{the unseen large garment}
\garmentsequence{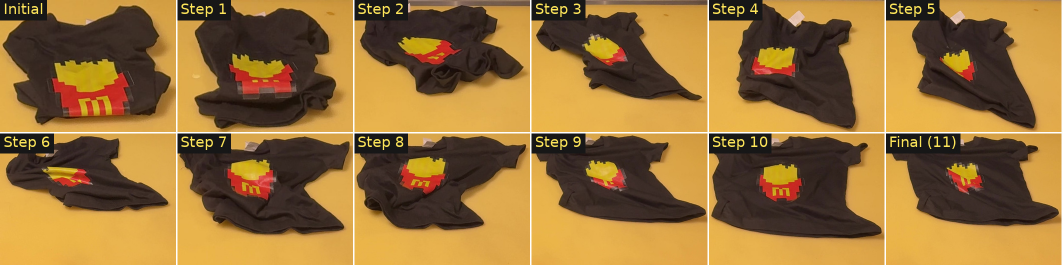}{the unseen small garment}
\garmentsequence{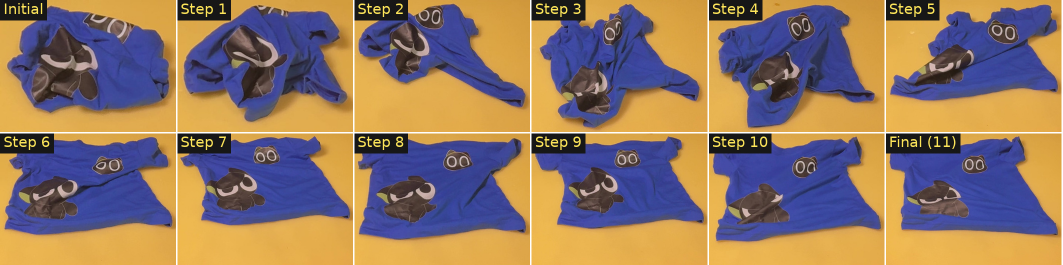}{the unseen small garment}

\clearpage

\end{document}